%% file: main.tex
\documentclass{article}

\usepackage[final,sglblindworkshop]{neurips_2026}
\workshoptitle{Foundations of LLM Post-Training in Changing Environments (FLLMPT)}

\usepackage[utf8]{inputenc}
\usepackage[T1]{fontenc}
\usepackage{url}
\usepackage{booktabs}
\usepackage{multirow}
\usepackage{amsfonts,amsmath,amssymb,amsthm,mathtools}
\usepackage{nicefrac}
\usepackage{microtype}
\usepackage{xcolor}
\usepackage{graphicx}
\usepackage{float}
\usepackage{placeins}
\usepackage{tikz}
\usetikzlibrary{backgrounds}
\usetikzlibrary{arrows.meta,positioning,calc}

\usepackage{colortbl}
\definecolor{colloss}{RGB}{243,247,252} %
\definecolor{colacc}{RGB}{253,245,246}  %
\definecolor{rowgray}{RGB}{246,246,246} %
\newcommand{\ns}{\phantom{^*}}          %
\newcommand{\p}{\,{+}}           %
\newcommand{\m}{\,{-}}           %

\usepackage[hidelinks]{hyperref}
\usepackage[capitalise,noabbrev]{cleveref}
\crefname{appendix}{Appendix}{Appendices}\Crefname{appendix}{Appendix}{Appendices}

\newtheorem{proposition}{Proposition}
\newtheorem{lemma}{Lemma}
\theoremstyle{remark}
\newtheorem{remark}{Remark}

\newcommand{\E}{\mathbb{E}}
\newcommand{\R}{\mathbb{R}}
\newcommand{\pp}{\,\mathrm{pp}}

\title{Active Preference Learning Under Deployment Shift and Ties}

\author{%
  Anass Al ammiri \qquad Sebastian Schmidt \qquad Stephan G\"unnemann\\
  Technical University of Munich
}

\begin{document}

\maketitle

\begin{abstract}

Preference labels are expensive in LLM post-training, motivating active methods that select the most informative comparisons. Many such methods assume a single, well-specified binary preference model. In practice, feedback sources, such as task domains or rater groups, may disagree, their proportions may differ between collection and deployment, and raters may report ties. When one reward model cannot represent all source preferences, changing where labels come from can change the learned reward model, even with unlimited data. We use a local bias--variance analysis to separate this persistent effect from estimation error. We derive the variance-minimizing source allocation among designs that use exact importance weights to preserve the deployment objective, and extend the approach to jointly select sources and response pairs. For tied feedback, we characterize a transition in the Rao--Kupper model with a fixed tie parameter: when ties are sufficiently likely, comparisons with equal predicted rewards no longer maximize information about the reward difference. Estimating the tie parameter from the same comparisons can reduce the information available about the reward margin. Across three datasets with source shift, optimized source allocation with importance weighting improves accuracy over pool-proportional allocation with the same weighting, while log-loss results depend on calibration and the choice of regularization. Matching source counts to deployment proportions as closely as possible, without importance weighting, remains competitive. On datasets with ties, selecting comparisons near the predicted information peaks does not reliably outperform uniform sampling. Together, these findings show that active preference collection should account for both where feedback comes from and how preferences are expressed.\footnote{Code and result records: \url{https://github.com/RandomAnass/active-learning-shift-tie}. Project page: \url{https://randomanass.github.io/active-learning-shift-tie/}.}
\end{abstract}

\section{Introduction}
\label{sec:intro}

Preference data do not arrive as one homogeneous pool. An LLM may be deployed across different task families, languages, communities, or safety objectives, while the available comparisons reflect a different mixture. Updating its reward model for the deployment therefore requires deciding which new comparisons to label. Under a fixed label budget, the collector chooses both a source and a response pair. A rater then returns a preference or, in many interfaces, a tie. The acquisition policy therefore determines which pairs receive labels and which labeled population is used to fit the model.

\begin{figure}[t] %
\centering
\begin{tikzpicture}[
  node distance=0.88cm and 0.9cm,
  box/.style={
    draw=blue!60!black, fill=white, rounded corners=3pt,
    align=center, minimum height=1.22cm, text width=2.7cm,
    font=\sffamily\footnotesize, inner sep=4pt
  },
  evalbox/.style={
    box, draw=teal!65!black, fill=white
  },
  fitbox/.style={
    box, draw=blue!45!black, fill=white
  },
  arr/.style={-{Latex[length=1.8mm, width=1.3mm]}, thick, draw=black!75},
  shiftarr/.style={
    {Latex[length=1.4mm, width=1.0mm]}-{Latex[length=1.4mm, width=1.0mm]},
    densely dashed, semithick, draw=black!45, opacity=0.45
  }
]

\node[box] (pool) {
  \textbf{Candidate pool}\\[2pt]
  $\pi_k P_k$
};
\node[box, right=of pool] (query) {
  \textbf{Query}\\[1pt]
  $(k,z) \sim m_k G_k$\\
  $z=\phi(x_a)-\phi(x_b)$
};
\node[box, right=of query] (label) {
  \textbf{Observe label}\\[2pt]
  $Y\in\{+,-,0\}$
};

\node[evalbox, below=of pool] (target) {
  \textbf{Deployment law}\\[2pt]
  $q_k P_k$
};
\node[evalbox, below=of query] (risk) {
  \textbf{Evaluate risk}\\[2pt]
  $R_q(\hat\theta)$
};
\node[fitbox, below=of label] (fit) {
  \textbf{Fit reward model}\\[2pt]
  pooled $\hat\theta$
};

\begin{scope}[on background layer]
  \draw[draw=blue!45!black!45, fill=blue!3, rounded corners=5pt]
    ($(pool.north west)+(-0.22,0.42)$) rectangle ($(label.south east)+(0.22,-0.16)$);
  \node[anchor=north west, font=\sffamily\scriptsize\bfseries, text=blue!65!black]
    at ($(pool.north west)+(-0.12,0.38)$) {Active Preference Collection};

  \draw[draw=teal!55!black!45, fill=teal!4, rounded corners=5pt]
    ($(target.north west)+(-0.22,0.42)$) rectangle ($(risk.south east)+(0.22,-0.16)$);

  \draw[shiftarr] ([xshift=0.35cm]pool.south) -- 
    node[pos=0.32, right=1pt, font=\sffamily\scriptsize, text=black!60, opacity=0.55] {shift}
    ([xshift=0.35cm]target.north);

  \node[anchor=north west, font=\sffamily\scriptsize\bfseries, text=teal!65!black]
    at ($(target.north west)+(-0.12,0.38)$) {Target Evaluation};

  \draw[draw=blue!35!black!35, fill=blue!2, rounded corners=5pt]
    ($(fit.north west)+(-0.22,0.42)$) rectangle ($(fit.south east)+(0.22,-0.16)$);
\end{scope}

\draw[arr] (pool) -- (query);
\draw[arr] (query) -- (label);
\draw[arr] (label) -- (fit);
\draw[arr] (fit) -- (risk);
\draw[arr] (target) -- (risk);

\node[anchor=north, font=\sffamily\scriptsize\bfseries, text=blue!55!black,
      fill=blue!2, inner xsep=3pt, inner ysep=1pt, rounded corners=1pt]
  at ($(fit.north)+(0,0.39)$) {Pooled Estimation};

\end{tikzpicture}
\caption{Collection and deployment. The collector chooses a source and
response pair before observing a preference ($+$ or $-$) or tie ($0$).
Changing the collection law can change the target and variance of the
fitted model; $q$ specifies deployment evaluation. Within source $k$,
$P_k$ and $G_k$ are the deployment and queried pair distributions.}
\label{fig:overview}
\end{figure}
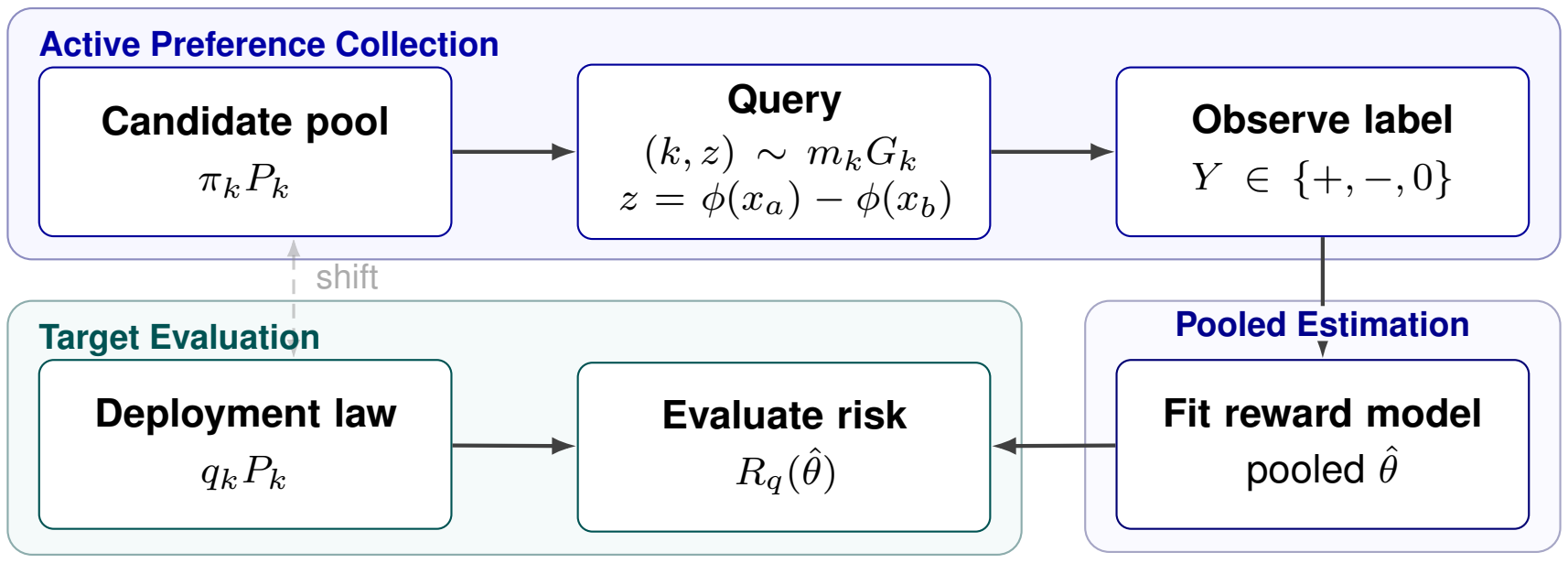

We consider a single post-deployment update (\cref{fig:overview}). An existing pool has source mixture $\pi$, the next deployment is evaluated under a specified mixture $q$, and the learner allocates a budget of new labels before refitting. Later update steps can be analyzed in the same way; estimating a changing $q$ is outside our scope. 

Active preference methods often rank response pairs by entropy, margin, or optimal-design scores under a binary preference model \citep{muldrew2024apl,shen2025active,scheid2024}. Other work studies allocation across teachers or domains, or permits indifference responses \citep{barnett2023multiple,longpre2022mdal,li2023mdal,biyik2020easy}. 

We study how these choices affect a single reward model fitted to comparisons from multiple sources (a pooled model) and evaluated under a specified deployment mixture. When sources disagree, changing their allocation can move the fitted population target; selecting pairs within each source can change that source's influence on the fit. Tied outcomes add a further distinction: comparisons that are close in predicted reward need not be the most informative about the reward margin.

Our contribution can be summarized as:
\begin{itemize}\setlength{\itemsep}{1pt}
\item \textbf{Source allocation under deployment shift.} We specialize the classical bias--variance decomposition and Neyman allocation to heterogeneous preference sources. The analysis distinguishes movement of the pooled target from estimation error and gives the variance-minimizing allocation within an exact target-preserving importance-weighted class.
\item \textbf{Information in tied comparisons.} We characterize the exact $\nu=3$ transition in the Rao--Kupper information maximizer and derive its off-zero locations. We then show how estimating a shared tie parameter changes batch information through the Schur complement.
\item \textbf{Joint source--pair design.} We give a condition for preserving the pooled deployment target under joint selection and derive an importance-weighted proposal. A single-corpus test finds gains over deployment sampling but not over pair-only weighting (\cref{app:bridge}).
\end{itemize}
Across the experiments, feasible source-count matching and uniform pair sampling remain competitive. 

The results support an analysis of when acquisition changes the target or the available information, rather than a general claim of improved acquisition performance.

\Cref{sec:related,sec:model} cover related work and the model; \cref{sec:mix,sec:lemma,sec:joint-design} present the source-allocation, tie and joint-design results; \cref{sec:experiments} evaluates them; and \cref{sec:open} discusses limitations.

\section{Related Work}
\label{sec:related}

\paragraph{Active Pair Acquisition.} Active preference methods select response pairs or lists by entropy, reward margin, or optimal-design scores under binary or ranking models \citep{muldrew2024apl,shen2025active,scheid2024,mukherjee2024optimal}. Related work permits indifference responses \citep{biyik2020easy}. \citet{li2025onepass} formulate online RLHF as a contextual preference bandit and use online mirror descent for one-pass reward-model updates, including active collection and deployment-time adaptation. Their analysis uses a realizable linear reward and binary Bradley--Terry feedback. We instead examine how source and pair selection affect a misspecified pooled deployment target and how tied outcomes change query information.

\paragraph{Source Allocation.} Methods select among teachers using modeled rationality and expected information value \citep{barnett2023multiple}, jointly select conversations and teachers by D-optimal design \citep{liu2024dual}, and allocate labels across domains \citep{longpre2022mdal,li2023mdal}. Our question connects pair acquisition and source allocation: when sources disagree and one pooled reward model is evaluated under a specified deployment mixture, which source--pair tuples should receive labels?

\paragraph{Deployment Shift and Weighting.} Under misspecification, the fitted estimand can depend on the sampling law \citep{white1982mle,bach2006active}; importance weighting and covariate-shift active learning correct either the objective or the sampling distribution \citep{shimodaira2000,bach2006active,beygelzimer2009iwal,imberg2020optimal}. In alignment, off-policy corrected reward modeling weights already collected comparisons \citep{ackermann2025ocrm}. IW-DPO likewise reweights an existing preference corpus toward a labeled target-validation distribution, assuming target support is contained in training support \citep{lodkaew2025iwdpo}. WPO weights offline pairs by current-policy likelihood \citep{zhou2024wpo}, whereas DoReMi and RegMix optimize or predict pretraining-corpus mixtures \citep{xie2023doremi,liu2025regmix}. We instead choose source counts before labels are purchased. When only the observed source mixture changes, the exact source weight is $q_k/m_k$; our additional questions are how $m$ moves a misspecified pooled target and which target-preserving $m$ minimizes variance. Contemporaneous work characterizes what misspecified Bradley--Terry fitting recovers for a fixed comparison distribution \citep{pukdee2026recover}; our criterion is deployment-specific and includes the finite-budget placement--variance trade-off.

\paragraph{Heterogeneous Preferences.} Preference mixtures motivate personalization \citep{park2024rlhf,poddar2024vpl}, impossibility results for a single reward \citep{chakraborty2024maxmin}, hidden-context aggregation \citep{siththaranjan2024dpl}, heterogeneous-rater models \citep{liu2025hetero}, and group robustness \citep{sagawa2020groupdro}. Here sources are observed strata, deployment weights are supplied by the decision maker, and the estimand remains one pooled model evaluated under those weights.

\paragraph{Tied Comparisons.} Rao--Kupper and Davidson extend Bradley--Terry to three outcomes \citep{raokupper1967ties,davidson1970ties}; response-surface fitting and designs for the Rao--Kupper form date to \citet{springall1973response} \citep[see][]{vanberkum1987optimal}. \citet{biyik2020easy} use a Rao--Kupper-equivalent response model for active reward learning, including an unknown user-specific tie threshold, while preference-optimization methods retain or create ties \citep{chen2024dpoties,guo2025todo}. For policy optimization, \citet{lv2026silent} use a separate proxy labeler and fixed reward-margin threshold to construct ties, then optimize them with tie-aware objectives. This addresses proxy-label construction and downstream policy optimization. \textbf{We study active query geometry under an explicit outcome model}. Our contribution is the transition in the most informative Rao--Kupper margin, its maximizers, and the batch correction when the tie parameter is estimated jointly. The conditional curvature studied by \citet{lv2026silent} conditions on a tied label; our Fisher information averages over all three possible outcomes. Appendix~\ref{app:silent-relation} maps the distinct parametrizations.

\section{Model}
\label{sec:model}

A query consists of an observed source $k$ and a response pair with feature difference $z$. Its label $Y$ is unknown when the query is chosen. The collection policy determines the distribution of $(k,z)$, the labeler supplies $Y$, and the learner fits one pooled reward model. We evaluate that model under the deployment distribution. With frozen-encoder features, we can study separately how source allocation changes the fitted population target (\cref{sec:mix}) and how pair selection changes information, including when ties are allowed (\cref{sec:lemma}).

\paragraph{Sources and Deployment.} A \emph{source} is an observed stratum whose conditional comparison or label law may differ from the others, for example a task family, language, community, or labeling objective. The pool mixture $\pi$ describes which unlabeled candidates are available; the acquisition mixture $m$ describes which sources receive labels; and the deployment mixture $q$ is the decision-maker's target distribution for evaluation. This distinction matters in practice: $\pi$ is what is available, $m$ is what the learner chooses to label, and $q$ is what the fitted model is judged on. We treat $q$ as specified rather than inferred, so every target-preservation claim is conditional on that choice rather than a worst-case guarantee.

For a prompt with responses $x_a$ and $x_b$, let
$z=\phi(x_a)-\phi(x_b)\in\R^d$ be the difference between their frozen-encoder representations. A preference vector $\theta$ assigns margin $\xi=\theta^\top z$. A labeler chooses among three options: prefer the first response, prefer the second, or report a tie. The source-allocation experiments use binary Bradley--Terry logistic regression \citep{bradley1952rank}. For the tie analysis, we use the Rao--Kupper extension with tie parameter $\nu\geq1$:
\begin{equation}
\label{eq:rk}
p_+(\xi)=\frac{e^\xi}{\nu+e^\xi},\qquad
p_-(\xi)=\frac{1}{1+\nu e^\xi},\qquad
p_0(\xi)=\frac{(\nu^2-1)e^\xi}{(\nu+e^\xi)(1+\nu e^\xi)}.
\end{equation}
Here $p_+$ and $p_-$ denote the two strict preferences, and $p_0$ denotes a tie. Setting $\nu=1$ recovers binary Bradley--Terry. At zero margin, $p_0(0)=(\nu-1)/(\nu+1)$; thus $\nu=3$ corresponds to a $50\%$ zero-margin tie probability.

\section{Where to Collect: Source Allocation Can Move the Target}
\label{sec:mix}

Our goal is to collect labels so that one pooled reward model performs well under the deployment mixture $q$. The first design choice is how to divide the label budget across sources. Without weighting, a change in source counts can change the population target of the fit. We quantify this effect under a local quadratic model, then minimize variance among importance-weighted allocations that preserve the deployment objective.

\paragraph{How allocation changes the estimand.} Suppose that a labeling pool contains $K$ sources. Source $k$ has local optimum $\theta_k$, curvature $H_k\succ0$ on the retained feature support, and score noise covariance $V_k$. Let $R_k(\theta)$ be the population risk of source $k$ and $s_k(\theta)$ the score (negative loss gradient) of one labeled comparison from that source. Under the exact local model
\begin{equation}
R_k(\theta)=\frac12\|\theta-\theta_k\|_{H_k}^2,
\qquad
s_k(\theta)=H_k(\theta_k-\theta)+\varepsilon_k,
\quad
\E\varepsilon_k=0,
\quad
\operatorname{Var}(\varepsilon_k)=V_k,
\label{eq:local-source-model}
\end{equation}
an unweighted fit with a fraction $m_k$ of its labels from source $k$ targets
\begin{equation}
\theta_m=A_m^{-1}\sum_{k=1}^Km_kH_k\theta_k,
\qquad A_m=\sum_{k=1}^Km_kH_k.
\label{eq:pseudotrue}
\end{equation}

Here $A_m$ is the pooled curvature under $m$, so $\theta_m$ is a curvature-weighted average of the source optima. When all $\theta_k$ agree, allocation changes only precision.  When they differ, \cref{eq:pseudotrue} shows the qualitatively different effect: changing the source quotas changes  the curvature-weighted compromise learned by the pooled model, even with unlimited labels (two-source example in \cref{app:worked-example}). %
\paragraph{Placement versus estimation.} Let $q$ be the deployment mixture, $H_q=\sum_kq_kH_k$, and $\theta_q=\theta_m|_{m=q}$. The next proposition separates target movement from finite-sample uncertainty.

\begin{proposition}[Fixed-Quota Deployment Decomposition]
\label{prop:shifted-main}
Acquire deterministic source counts $n_k=Tm_k$ and draw independently within and across sources according to \cref{eq:local-source-model}. Let $B_m=\sum_km_kV_k$, and let $\hat\theta_m$ solve the unweighted estimating equation. Then
\begin{align}
\E\!\left[R_q(\hat\theta_m)-R_q(\theta_q)\right]
&=
\underbrace{\frac12\|\theta_m-\theta_q\|_{H_q}^2}_{\text{placement error}}
+\underbrace{\frac1{2T}\operatorname{tr}
\!\left(H_qA_m^{-1}B_mA_m^{-1}\right)}_{\text{estimation error}}.
\label{eq:deployment-risk}
\end{align}
The first term persists with the budget, whereas the second is $O(T^{-1})$. If the information identity holds sourcewise, $V_k=H_k$, the estimator covariance reduces to $T^{-1}A_m^{-1}$.
\end{proposition}

This decomposition is the exact fixed-quota counterpart of the misspecified-model expansion of \citet{bach2006active} (asymptotic, for randomly sampled inputs) and has the form of squared bias plus variance: the first term measures how closely the fitted target aligns with the optimal deployment objective, whereas the second measures estimation precision. Consequently, optimizing only Fisher information addresses the second term while potentially worsening the first.

\paragraph{Beyond the quadratic approximation.} For arbitrary differentiable convex per-source risks, write $R_u(\theta)=\sum_k u_kR_k(\theta)$, let $\theta_\star(u)=\arg\min_\theta R_u(\theta)$, and define the Bregman divergence $D_f(a,b)=f(a)-f(b)-\nabla f(b)^\top(a-b)$. Since $\nabla R_q(\theta_\star(q))=0$,
\begin{equation}
R_q\!\left(\theta_\star(m)\right)-R_q\!\left(\theta_\star(q)\right)
=D_{R_q}\!\left(\theta_\star(m),\theta_\star(q)\right).
\label{eq:global-placement}
\end{equation}
Thus the existence and non-negativity of placement error are global; the quadratic approximation supplies its closed form. Source weights $q_k/m_k$ exactly restore the population objective $R_q$ whenever the deployment support is retained, although source-only weights cannot correct a change in the within-source comparison law.

The sandwich form in \cref{eq:deployment-risk} matters under misspecification: a Fisher-only design additionally assumes information equality. \Cref{app:proofs} treats random counts and finite pools.

\paragraph{Keeping the target fixed with importance weighting.} Importance weighting (IW) can hold the target fixed while source allocation controls variance. For any feasible fixed allocation $m$ with $m_k>0$ whenever $q_k>0$, weight every source-$k$ row by $w_k=q_k/m_k$. The expected weighted objective is exactly $R_q$, regardless of $m$. This is the source-stratified form of the standard change of measure used by \citet{lodkaew2025iwdpo}. We next ask how to choose $m$ within this target-preserving class; the proposition is unpenalized, and its penalized experimental form follows it. In source-IW expressions, sums are over $q_k>0$; other sources receive zero weight.

\begin{proposition}[Variance-Optimal Source Importance Weighting]
\label{prop:optimal-source-iw}
Under \cref{eq:local-source-model}, let $a_k=\operatorname{tr}(V_kH_q^{-1})$ and assume $a_k>0$ for every source with $q_k>0$. Acquire fixed positive counts $n_k=Tm_k$ on those sources, with independent observations within and across sources, and solve
\begin{equation}
0=\sum_{k=1}^Kq_k\frac1{n_k}\sum_{i=1}^{n_k}s_{ki}(\theta).
\label{eq:source-iw-ee}
\end{equation}
For every feasible $m$, $\E\hat\theta_{\mathrm{IW}}=\theta_q$ and
\begin{equation}
\operatorname{Cov}(\hat\theta_{\mathrm{IW}})
=\frac1T H_q^{-1}
\left(\sum_{k=1}^K\frac{q_k^2}{m_k}V_k\right)H_q^{-1}.
\label{eq:source-iw-cov}
\end{equation}
The expected deployment excess risk is $(2T)^{-1}\sum_k q_k^2a_k/m_k$. Over continuous allocations, it is minimized by
\begin{equation}
\boxed{m_k^{\mathrm{IW}\star}
=\frac{q_k\sqrt{a_k}}{\sum_jq_j\sqrt{a_j}}.}
\label{eq:optimal-source-iw}
\end{equation}
With positive per-label costs $c_k$ and monetary budget $\mathcal C$, the corresponding continuous interior count is $n_k^\star=\mathcal Cq_k\sqrt{a_k/c_k}/\sum_jq_j\sqrt{a_jc_j}$. With caps or mandatory lower counts, this formula applies to the free sources after feasibility is established; zero-variance boundaries are handled by those lower counts rather than by assigning a positive-$q$ source no observations.
\end{proposition}

\paragraph{From theory to implementation.} The propositions describe how allocation affects the fitted target and the estimator's variance under fixed quotas, independent draws, and unpenalized estimation in the local model of \cref{eq:local-source-model}. Applying the allocation rules requires source quantities that are initially unknown, so we estimate them from a pilot sample. We keep the pilot's training observations in the final fit to use the label budget efficiently, and we add ridge because the feature dimension is comparable to the number of labels, and cap quotas by the available source pools. These choices define the allocation criteria tested in our logistic-regression experiments (\cref{app:a1-tables}). Since pilot labels influence both allocation and fitting, their contribution must also enter the risk calculation. \Cref{prop:adaptive-affine} accounts for this dependence and for ridge within the local model. Logistic fitting and sampling from finite pools remain outside this result (\cref{tab:theory-procedure}).

\Cref{prop:optimal-source-iw} is a source-stratified Neyman allocation \citep{neyman1934representative,chen2020multiwave}; \citet{imberg2020optimal} give the unit-level analogue. It is optimal within the stated exact target-preserving IW class, not among all finite-budget biased estimators. An unweighted placement-aware allocation may outperform it at finite $T$ by accepting placement error for a larger variance reduction. A fixed allocation with nonzero placement error is eventually worse than an exactly weighted estimator, whose risk is $O(T^{-1})$; with equal $a_k$, the best unweighted allocation is never worse (\cref{app:worked-example}).

\paragraph{Questions for the experiments.} In the deployment-shift experiments (\cref{sec:exp-alloc}), we investigate three questions: \textbf{(i)} how much loss is caused by changing source quotas rather than within-source selection; \textbf{(ii)} whether that loss shrinks when sources share one preference vector; and \textbf{(iii)} how unweighted placement-aware allocation compares with Pool-IW and \cref{eq:optimal-source-iw}.

Two unweighted baselines anchor these comparisons. The deployment-proportional baseline draws its acquired batch from $q$ after a shared pool-proportional pilot, so the final labeled set need not follow $q$. A feasible final-count-matching control chooses the closest feasible pilot-plus-batch source counts to $q$ and evaluates whether retaining the pilot affects deployment performance.

\section{Which Pair to Query: Ties Can Move the Information Peak}
\label{sec:lemma}
The previous section asked where labels should come from. We now ask which response pairs to label within a source.  Classical margin sampling favors pairs with a predicted margin near zero. We ask whether such pairs remain the most informative when raters may report ties. We first treat the Rao--Kupper tie parameter as known, then consider estimating it from the same comparisons.

\begin{lemma}[Rao--Kupper Fisher Profile]
\label{lem:rk}
For \cref{eq:rk}, the scalar Fisher information for the reward margin $\xi$ is
\begin{equation}
\lambda_\nu(\xi)=
\frac{\nu^2e^\xi(\nu e^{2\xi}+2e^\xi+\nu)}
{(\nu+e^\xi)^2(1+\nu e^\xi)^2}.
\label{eq:lambda}
\end{equation}
It is even in $\xi$, with $\lambda_\nu(0)=2\nu^2/(\nu+1)^3$. For $1\leq\nu\leq3$, its unique maximum is $\xi=0$. For $\nu>3$, $\xi=0$ is a local minimum and the two global maxima are $\xi=\pm\log t_\nu$, where
\begin{equation}
t_\nu=\frac12\left[
\left(\nu-\frac3\nu\right)
+\sqrt{\left(\nu-\frac3\nu\right)^2-4}\right].
\label{eq:rk-peak}
\end{equation}
Write $\xi_\nu^\star=0$ for $\nu\leq3$ and $\xi_\nu^\star=\log t_\nu$ otherwise.
\end{lemma}

\begin{figure}[tbp]
\centering
\includegraphics[width=\linewidth]{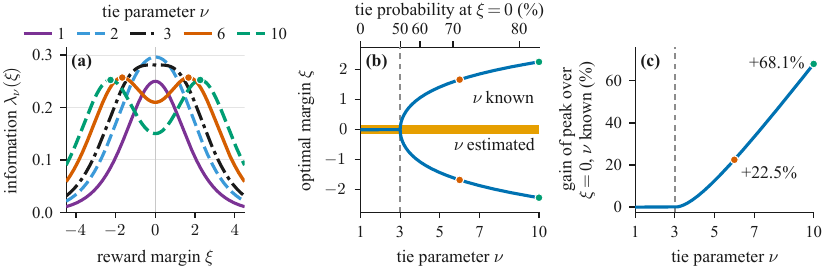}
\caption{Scalar Rao--Kupper information about the reward margin $\xi$ (dots mark $\nu\in\{6,10\}$).
\textbf{(a)} For fixed $\nu$, $\lambda_\nu(\xi)$ transitions from a single peak at $\xi=0$ ($1\leq\nu\leq3$) to two symmetric peaks ($\nu>3$).
\textbf{(b)} At $\nu=3$ ($50\%$ zero-margin tie rate), the known-$\nu$ maximizer bifurcates to $\pm\xi_\nu^\star$ (\cref{eq:rk-peak}), whereas jointly estimating $\nu$ keeps the optimum at $\xi=0$ for all $\nu>1$ (\cref{eq:schur}; gold band).
\textbf{(c)} Even for known $\nu$, the relative information gain over $\xi=0$ (\cref{eq:peak-curvature-ratio}) grows slowly near the threshold and does not determine the best multidimensional batch.}
\label{fig:rk-information}
\end{figure}

\paragraph{What the threshold means.} \emph{The question is not only whether ties reduce information near zero, but where the information is maximized}. \Cref{lem:rk} identifies the exact transition and the two off-zero maximizers. At $\nu=3$, the zero-margin tie probability is $1/2$. Above this value, the two maxima emerge continuously from zero, so their information advantage is initially small. This is a statement about information in the scalar reward margin for fixed $\nu$; it does not by itself identify the best batch for estimating a multidimensional reward model (\cref{fig:rk-information}).

\paragraph{Known tie parameter.} The calculation is straightforward. \Cref{eq:lambda} is the known Rao--Kupper information weight \citep[Eq.~1.5.2]{vanberkum1987optimal}. For Davidson's tie model, which coincides with the Partial Credit Model, \citet{akkermans1997trinary} prove the analogous transition from unimodal to bimodal information at $\nu_D=4$ (\cref{app:three-category}). Rao--Kupper instead defines ties via cumulative logistic thresholds, corresponding to Samejima's Graded Response Model \citep{samejima1969graded}, for which we did not find this transition stated. Above $\nu=3$, zero is a local trough, while arbitrarily large margins are still uninformative. For known $\nu$, the scalar criterion favors $|\xi|=\xi_\nu^\star$. Replacing $\nu$ with an independent estimate gives a plug-in criterion whose accuracy depends on that estimate. In either case, information about $\theta$ also depends on the feature directions through $zz^\top$.

\paragraph{Estimated tie parameter.} In practice, $\nu$ is rarely known and must be estimated alongside the reward model $\theta$, which reduces the information available about $\theta$. For $\nu>1$ and conditionally independent labels given fixed query features, jointly estimating $\kappa=\log\nu$ from a batch $\mathcal B$ yields the Schur-complement information
\begin{equation}
I_{\mathrm{eff}}(\mathcal B)=I_{\theta\theta}(\mathcal B)
-I_{\theta\kappa}(\mathcal B)I_{\kappa\kappa}(\mathcal B)^{-1}
I_{\kappa\theta}(\mathcal B).
\label{eq:batch-efficient-information}
\end{equation}
We sum the Fisher information over the batch before taking the Schur complement because all comparisons share a single tie parameter. In the homogeneous scalar setting (\cref{app:proofs}, \cref{eq:Jcrit}), this nuisance penalty completely erases the off-zero advantage: when $\nu$ is estimated solely from the acquired batch, $\xi=0$ remains optimal for all $\nu>1$ (\cref{fig:rk-information}b). Off-zero queries beat $\xi=0$ in this scalar setting only if independent prior information about $\kappa$ exceeds a critical per-query threshold $J_{\mathrm{crit}}(\nu)$. In $d>1$ dimensions, however, a single shared tie parameter induces a rank-one penalty $I_{\theta\kappa}I_{\kappa\kappa}^{-1}I_{\kappa\theta}$ that only reduces information along one feature direction $I_{\theta\kappa}(\mathcal B)\in\R^d$, while a noisy estimate $\hat\nu$ can still misplace a plug-in acquisition band.

\paragraph{Empirical evaluation.} We compare acquisition in controlled Rao--Kupper data (\cref{app:ties}) and in real tied-feedback data with fitted tie parameters below and above $\nu=3$ (\cref{sec:exp-ties}), with $\nu$ estimated either from disjoint data or from the acquired comparisons.

\section{Designing Sources and Comparisons Jointly}
\label{sec:joint-design}
\Cref{sec:mix} chose source counts while keeping each source's pair distribution fixed, whereas \cref{sec:lemma} selected pairs within a single source. These two choices interact: selecting pairs changes the feature directions and margins observed within a source, changing its curvature $H_k$ and therefore its weight in the pooled target (\cref{eq:pseudotrue}) even when source counts are unchanged. We therefore formulate a joint objective for source and pair selection, while allowing the policy to sample a source first and then a pair. We first give a local target-preservation condition and then an importance-weighted proposal. The controlled evaluation in \cref{app:bridge} compares this proposal with source-only, pair-only, and deployment sampling.

Let $P_k$ be the deployment pair distribution in source $k$, let $G_k$ be its queried distribution, and assume here that source $k$ is locally well specified by $(\theta_k,\nu_k)$ so changing $G_k$ changes curvature but not $\theta_k$. Define
\begin{equation}
H_k(G_k)=\E_{z\sim G_k}
\!\left[\lambda_{\nu_k}(\theta_k^\top z)zz^\top\right],
\qquad H_{m,G}=\sum_km_kH_k(G_k).
\label{eq:joint-source-curvature}
\end{equation}
Assume the displayed Hessians are finite and nonsingular on the retained support. The local pooled target is
\begin{equation}
\theta_{m,G}=H_{m,G}^{-1}\sum_km_kH_k(G_k)\theta_k.
\label{eq:joint-pseudotarget}
\end{equation}

\begin{proposition}[Target Preservation Under Joint Design]
\label{prop:joint-target}
Let $\theta_{q,P}$ denote \cref{eq:joint-pseudotarget} under deployment design $(q,P)$. Then
\begin{equation}
\boxed{\theta_{m,G}=\theta_{q,P}
\quad\Longleftrightarrow\quad
\sum_km_kH_k(G_k)(\theta_{q,P}-\theta_k)=0.}
\label{eq:joint-target-condition}
\end{equation}
Consequently, $m=q$ need not preserve the deployment target after source-specific comparison selection. If $H_k(G_k)=c_kH_k(P_k)$ with $c_k>0$, then $m_k=(q_k/c_k)/(\sum_jq_j/c_j)$ is target preserving. Among allocations supported on $\{k:q_k>0\}$, this rule is also necessary when the vectors $H_k(P_k)(\theta_{q,P}-\theta_k)$ are affinely independent.
\end{proposition}

Matching deployment counts therefore need not preserve the pooled target when within-source pair selection alters source curvature. To see the scale of this effect under tied feedback, suppose pair selection in a source with $\nu>3$ shifts queries from zero margin to the Rao--Kupper peak $\pm\xi_\nu^\star$ while holding the feature distribution of $zz^\top$ fixed. The resulting scalar curvature multiplier $c_k$ is
\begin{equation}
\frac{\lambda_\nu(\xi_\nu^\star)}{\lambda_\nu(0)}
=\frac{(\nu+1)^2}{8(\nu-1)}
=1+\frac{(\nu-3)^2}{8(\nu-1)},\qquad \nu>3,
\label{eq:peak-curvature-ratio}
\end{equation}
which is only $1.0049$ at $\nu=3.3$ and $1.0227$ at $\nu=3.7$ (\cref{fig:rk-information}c). Real selectors also change feature norms and directional coverage through $zz^\top$, so \cref{eq:peak-curvature-ratio} is neither a ceiling nor a performance prediction.

\paragraph{A Target-Preserving Joint Proposal.} Let $f(k,z)=q_kp_k(z)$ be the deployment density and $h(k,z)=m_kg_k(z)$ an iid acquisition proposal with deployment overlap. Weight an observed score by $w=f/h$, and let $a(k,z)>0$ be the conditional second moment of the score at $(k,z)$ in the deployment-risk metric (\cref{eq:joint-local-value}). The leading weighted deployment variance is proportional to $\int f^2a/h$; Cauchy--Schwarz gives
\begin{equation}
\boxed{h^\star(k,z)=\frac{f(k,z)\sqrt{a(k,z)}}{\int f\sqrt a}.}
\label{eq:joint-optimal-proposal}
\end{equation}
This is the deployment-weighted source--pair form of square-root optimal sampling \citep{imberg2020optimal}. Thus $m_k^\star\propto q_k\E_{P_k}[\sqrt{a(k,Z)}]$ and $g_k^\star(z)\propto p_k(z)\sqrt{a(k,z)}$. \Cref{app:proof-joint-design} gives the definition of $a$, the assumptions, a mixture with the deployment law that bounds the weights, and the fixed-quota version.

\paragraph{Takeaway.} In theory, importance weights $f/h$ preserve the deployment target while sampling proportional to $f\sqrt{a}$ (\cref{eq:joint-optimal-proposal}) minimizes the leading estimation variance among iid proposals. In practice, our finite-pool implementation uses integer quotas, sampling without replacement, normalized weights, and ridge regularization, so this optimality statement does not carry over unchanged. In a controlled test on one corpus (\cref{app:bridge}), joint weighting reduces deployment log loss over deployment sampling by $.0057$ at $T=2{,}000$ and $.0011$ at $T=10{,}000$. Weighting pairs within fixed deployment source quotas performs similarly, so the test gives no evidence of an additional gain from adapting source quotas.

\FloatBarrier

\section{Experiments}
\label{sec:experiments}
The experiments address three questions. \textbf{First}, how do source allocation and weighting affect deployment performance when sources disagree (\cref{sec:exp-alloc})? \textbf{Second}, does selecting near a Rao--Kupper information peak improve performance over zero-margin and uniform sampling (\cref{sec:exp-ties})? \textbf{Third}, does joint source--pair selection add value beyond selecting pairs alone (\cref{app:bridge})? The primary source-allocation protocol selects the ridge penalty by validation accuracy and evaluates predictions without temperature calibration. We examine sensitivity to calibration and ridge selection in \cref{app:calib-robust}.

\subsection{Source Allocation under Deployment Shift}
\label{sec:exp-alloc}

\paragraph{Setup.} To evaluate source allocation under deployment shift, we tilt the pool mixture $\pi$ toward a single target source $k$: $q_\lambda=(1-\lambda)\pi+\lambda\delta_k$, where $\delta_k$ puts all mass on source $k$. The primary study uses a strong shift ($\lambda=.8$), frozen Qwen features, $T=4{,}000$ unit-cost labels, and $20$ paired seeds across three datasets that range from related source domains to deliberately conflicting objectives. In each dataset, we evaluate two separate target sources: SHP \citep[Stanford Human Preferences;][]{ethayarajh2022shp} treats subreddits as sources and targets AskHR or LegalAdvice; UltraFeedback \citep[UF;][]{cui2023ultrafeedback} uses prompt-origin families and targets Flan-CoT or TruthfulQA; and HH-RLHF \citep[HH;][]{bai2022hh} uses collection objectives and targets Harmless or Helpful.

\paragraph{Evaluation.} In the source study, deployment log loss is primary and accuracy is
secondary; targets are averaged within seed. The tie study uses ternary
accuracy, with log loss as a calibration check. Detailed methods and absolute results appear in \cref{app:a1-tables,app:repro}.

Every method shares a pool-proportional pilot: a validation fold of $330$
labels selects the shared ridge penalty. The remaining $990$ pilot labels
enter the final fit and estimate the design quantities, and each method
acquires $2{,}680$ more labels ($N_{\rm fit}=3{,}670$). Source identities and frozen features are visible during acquisition; labels for unqueried candidates and the evaluation set are hidden.

We compare six methods (\cref{tab:arm-map}). Deployment sampling draws the new batch from $q$; final-count matching chooses the closest feasible pilot-plus-batch source counts to $q$. Both fit without weights. Pool-IW samples according to pool availability; Opt-IW uses a pilot estimate of the variance-minimizing allocation. Both weight by deployment proportions divided by realized final-fit source proportions. Sandwich A-optimal and placement--variance allocation both fit without weights; they minimize estimated sandwich variance and the combined placement--variance objective, respectively (\cref{app:a1-tables}). Weighted fits use mean-one weights. We report the effective sample size (ESS), the largest weight, and sourcewise variance to show when a few observations dominate the fit.

\paragraph{Primary comparisons.} At $\lambda=.8$, we compare three pairs of methods using deployment log
loss and accuracy; the six tests are Benjamini--Hochberg (BH) adjusted
within each dataset.

\begin{table}[t]
  \centering
  \caption{Primary source-allocation contrasts at $T=4{,}000$ and $\lambda=0.8$, averaged over two targets within each of $20$ seeds. Entries are reductions in deployment log loss and percentage-point accuracy gains; positive values favor the first method. Stars remain significant after Benjamini--Hochberg correction over six planned tests within each dataset.}
  \label{tab:a1-main}
  \vspace{2pt}
  \small
  \renewcommand{\arraystretch}{1.0}
  \setlength{\tabcolsep}{5.5pt}
  \begin{tabular}{@{}l rrrrrr@{}}
    \toprule
    & \multicolumn{2}{c}{\textbf{SHP}} & \multicolumn{2}{c}{\textbf{UF}} & \multicolumn{2}{c}{\textbf{HH-RLHF}} \\
    \cmidrule(lr){2-3} \cmidrule(lr){4-5} \cmidrule(lr){6-7}
    \textbf{Contrast} & \multicolumn{1}{c}{Loss} & \multicolumn{1}{c}{Acc.} & \multicolumn{1}{c}{Loss} & \multicolumn{1}{c}{Acc.} & \multicolumn{1}{c}{Loss} & \multicolumn{1}{c}{Acc.} \\
    \midrule
    Opt-IW vs.\ Pool-IW                & $\p 0.0356^*$ & $\p 2.88^*$ & $\p 0.0279\ns$ & $\p 2.19^*$ & $\m 0.0299\ns$ & $\p 1.28^*$ \\
    Opt-IW vs.\ feasible count match   & $\m 0.0005\ns$ & $\m 0.47^*$ & $\p 0.0101\ns$ & $\m 0.03\ns$ & $\p 0.0018\ns$ & $\m 0.05\ns$ \\
    Placement--variance vs.\ sandwich  & $\p 0.0111^*$ & $\p 1.60^*$ & $\m 0.0041\ns$ & $\p 0.37\ns$ & $\m 0.0141\ns$ & $\p 1.13^*$ \\
    \bottomrule
  \end{tabular}
\end{table}

\paragraph{Result 1: weighting gains depend on the comparator and endpoint.} Under the primary protocol, Opt-IW significantly improves deployment log loss over Pool-IW only on SHP, while accuracy improves on all three datasets by $1.28$--$2.88$ points (\cref{tab:a1-main}). Median ESS fractions increase from $.062/.044/.278$ to $.659/.631/.980$ on SHP/UF/HH. Opt-IW does not significantly outperform feasible final-count matching; on SHP, its accuracy is $0.47$ points lower.

The loss results are sensitive to calibration and regularization. In HH, Opt-IW improves loss in $17$ of $20$ seeds, but three high-loss seeds reverse the mean contrast, and all evaluated methods have mean raw loss above $\ln 2$. Post-hoc temperature scaling on the $q$-weighted validation fold brings every method's mean loss below $\ln 2$. Selecting ridge by validation log loss instead of accuracy improves both endpoints for Opt-IW versus Pool-IW on all three datasets, but changes the acquisition and fitting protocol. These follow-ups qualify the primary comparison rather than replace it (\cref{app:calib-robust}).

\paragraph{Result 2: source-aware allocation matters under disagreement.} Placement--variance allocation improves accuracy over sandwich A-optimal allocation on SHP and HH after BH correction, but improves both endpoints only on SHP (\cref{tab:a1-main}). The loss-selected-ridge variant improves both endpoints on all three datasets (\cref{app:calib-robust}). In the broader comparison, constraining a global margin selector to deployment source quotas removes most of its accuracy deficit; unconstrained margin and pool-proportional acquisition can lose up to $12$ accuracy points on HH harmlessness at full tilt. Gaps among unweighted allocations shrink when labels are regenerated from one shared preference function. These controls are consistent with source disagreement contributing to the observed differences, but do not establish the exact fixed-quota decomposition for the adaptive, regularized procedure (\cref{app:broad-allocation}).

Across $42$ dataset--target--shift points, the full-matrix pseudo-target calculation tracks the ordering of known-mixture methods (Spearman $+0.75$; $+0.79$ on Qwen and $+0.55$ on Mistral; \cref{fig:pred,app:tables}). This supports target movement retrospectively, not label-free prediction. Absolute metrics, target-specific results, multi-encoder comparisons, and the LoRA evaluation are in \cref{app:a1-tables,app:broad-allocation,app:lora}.

\FloatBarrier

\subsection{Pair Selection across Tie Regimes}
\label{sec:exp-ties}

\paragraph{Question and setup.} Does the transition in \cref{lem:rk} change which comparisons are most informative? We compare zero-margin, fixed off-center ($|\xi|=1.67$, the $\nu=6$ peak), uniform, and history- or pilot-calibrated peak selection. History calibration uses prompts disjoint from acquisition and evaluation (for chess, earlier time periods); pilot-based and batch-recalibrated variants use acquired labels. Datasets:
Arena-55k votes \citep{chiang2024arena}, UltraFeedback variants, and
$154{,}146$ grandmaster chess games with draws as ties.

\begin{table}[t]
  \centering
  \caption{Differences in ternary accuracy between pair-selection methods at two label budgets; positive favors the first-listed method. Stars mark $p<0.05$ after Benjamini--Hochberg correction.} %
  \label{tab:main-ties}
  \small
  \renewcommand{\arraystretch}{1.0}
  \setlength{\tabcolsep}{9pt}
  \begin{tabular}{@{}l c l rr@{}}
    \toprule
    \textbf{Setting} & \textbf{History $\hat\nu$} & \textbf{Contrast} & \multicolumn{1}{c}{\textbf{$T=2$k}} & \multicolumn{1}{c}{\textbf{$T=10$k}} \\
    \midrule
    Arena-55k                & $2.04$ & zero vs.\ off-center            & $\p 0.68^*$ & $\p 0.31^*$ \\
    UF/Flan-NIV2             & $2.23$ & zero vs.\ off-center            & $\p 0.63^*$ & $\p 0.57^*$ \\
    UF truthfulness, adapted & $3.29$ & history-calibrated peak vs.\ zero & $\p 0.33^*$ & $\m 0.25\ns$ \\
    UF/UltraChat             & $5.33$ & history-calibrated peak vs.\ zero & $\m 0.28\ns$ & $\m 0.76^*$ \\
    \bottomrule
  \end{tabular}
\end{table}

\paragraph{Result 3: the scalar peak is not a reliable acquisition rule.} Below $\nu=3$, the zero-versus-off-center comparisons in \cref{tab:main-ties} favor zero margin, as both Rao--Kupper and binary Bradley--Terry predict. Above $3$, the scalar criteria differ, but the performance comparisons do not consistently favor the Rao--Kupper peak. Adapted UF has $\hat\nu=3.295$ (conditional calibration 95\% CI $[3.224,3.368]$), yet its $T=2$k peak gain disappears at $10$k and reverses with last-token pooling. Above-threshold UltraChat favors zero at $10$k. Chess improves over zero-margin selection at some budgets but not over uniform sampling. Batch recalibration also reverses Flan's $T=2$k zero-minus-off-center contrast from $+.63$ to $-1.81$ points.

Although the datasets span both tie regimes, they do not support the rule ``estimate $\nu$, then query its scalar peak.'' Each comparison contributes $\lambda_\nu(\xi)zz^\top$ to the Fisher matrix, so pair geometry, representation and calibration remain relevant. Correcting for the information lost to estimating $\nu$ (\cref{eq:batch-efficient-information}) changes none of the evaluated zero-versus-peak information rankings (\cref{app:tieschur,app:ties,app:ties-finetuned,app:ties-source}).

\FloatBarrier

\section{Discussion}
\label{sec:open}

\paragraph{What the evidence establishes.}
Preference acquisition can change both the population target of a pooled model and the information available to estimate it. The source analysis makes this distinction explicit for a specified deployment objective. The Rao--Kupper analysis identifies an exact change in the scalar information maximizer, while the experiments show why this is insufficient as a general acquisition rule. Optimized weighting improves some comparisons, but feasible count matching remains competitive; the joint experiment does not establish a gain over pair-only weighting.

\paragraph{Limitations.}
The analysis and experiments leave five limits. \textbf{(i) Deployment:} we take $q$ as supplied, assume stable within-source laws and require deployment support \citep{lodkaew2025iwdpo}; uncertainty in $q$ is not covered. \textbf{(ii) Estimation:} the exact fixed-quota results do not cover the experiments' combination of pilot-adaptive allocation, pilot reuse, finite-pool sampling and ridge (\cref{tab:theory-procedure}). \textbf{(iii) Representation and evaluation:} frozen encoders and one LoRA study do not establish behavior under full finetuning, and the joint proposal has been evaluated on one corpus. \textbf{(iv) Ties:} selector outcomes depend on representation and calibration; we do not evaluate downstream policy optimization \citep{lv2026silent}. \textbf{(v) Choice of target:} specifying $q$ is a substantive decision, and a poor choice can underrepresent groups.

\paragraph{Implications for evaluation.} Specify $q$ and check support; retain feasible final-count matching and uniform sampling as baselines. Compare acquisition methods using deployment loss, accuracy and weight diagnostics under a shared validation protocol. If a tie-aware peak is used, estimate its parameter on independent data and evaluate it against zero-margin and uniform sampling rather than assuming that its scalar information advantage transfers to predictive performance.

These comparisons separate changes in the deployment target from changes in estimation precision, providing a basis for evaluating acquisition methods even when their predictive gains are small.
\clearpage
\bibliographystyle{plainnat}
\bibliography{refs}

\newpage
\appendix
\crefalias{section}{appendix}\crefalias{subsection}{appendix}\crefalias{subsubsection}{appendix}
\Crefname{section}{Appendix}{Appendices}

\section{Additional Theory}
\label{app:additional-theory}

The following results separate the fixed-design assumptions from the pilot-adaptive experimental procedure. We first compare assumptions and implementation, then treat random source counts, a two-source example, the fitted design objective, and pilot reuse. Proofs of the main results are collected in \cref{app:proofs}.

\subsection{Theory and Experimental Procedure}
\label{app:theory-procedure}
\begin{table}[t]
\centering
\small
\caption{Assumptions of the main fixed-quota source-allocation propositions and their relation to the experiments. The exact identities require the assumptions in the middle column; the right column identifies departures in the implemented procedure.}
\label{tab:theory-procedure}
\begin{tabular}{@{}p{.19\linewidth}p{.33\linewidth}p{.40\linewidth}@{}}
\toprule
Assumption & Theory & Implementation \\
\midrule
Source counts & Fixed independently of outcomes & Quotas depend on pilot labels. Conditioning on their realized values does not restore the fixed-quota identity. \\
Pilot data & Independent draws under the stated design & Pilot labels determine quotas and are reused in fitting, creating dependence. \\
Loss and score & Quadratic risk; affine score with parameter-independent noise & Logistic fitting uses a local approximation whose remainder is not established here. \\
Regularization & Unpenalized estimation & Shared, validation-selected ridge changes both target and variance. \\
Sampling & Independent draws within and across sources & Pool caps and sampling without replacement change the covariance. \\
Representation & Fixed support and nonsingular curvature & Frozen encoders and projected design quantities do not ensure all local geometry assumptions. \\
Deployment & Specified $q$ with retained support & Constructed shifts are evaluated; uncertainty in $q$ is not covered. \\
\bottomrule
\end{tabular}
\end{table}
The calibration, ridge-selection and source controls assess robustness under particular alternatives. They do not prove an exact risk identity for pilot-adaptive, regularized fitting.

\subsection{Fixed quotas and random source counts}
\label{app:source-counts}

Random source counts add variability and can introduce estimator bias even under the affine-score model. The following result distinguishes this effect from the fixed-quota identity in \cref{prop:shifted-main}.

\begin{proposition}[Deployment excess risk at an arbitrary allocation]
\label{prop:shifted}
Fix a finite-dimensional parameter space and finitely many sources. Each source $k$ has exact quadratic risk $R_k(\theta) = \tfrac12\|\theta - \theta_\star^k\|^2_{H_\star^k}$ with $H_\star^k$ positive definite on this space, and linear score $s_k(\theta) = H_\star^k(\theta_\star^k - \theta) + \varepsilon$ with $\E\varepsilon = 0$ and $\operatorname{Var}(\varepsilon) = H_\star^k$, the noise being independent across draws. For an allocation $u$ write $H_u = \sum_k u_k H_\star^k$, let $\theta_\star(u)$ be the minimizer of $R_u = \sum_k u_k R_k$ (\cref{eq:pseudotrue}), and put $\mu_k(u) = H_\star^k(\theta_\star(u) - \theta_\star^k)$, so that $\sum_k u_k \mu_k(u) = 0$. Let $q$ be any deployment mixture and let $\hat\theta_T$ solve $\sum_{i \le T} s_{k_i}(\hat\theta_T) = 0$, where $k_i$ is the source of draw $i$.
\begin{enumerate}
\item[(i)] \emph{Fixed per-source counts.} If the counts $N_k = \#\{i : k_i = k\}$ are deterministic, with realized allocation $\hat m = N/T$, then for every $T$, exactly,
\begin{equation}
\label{eq:shifted}
\E R_q(\hat\theta_T) - R_q(\theta_\star(q))
\;=\; \underbrace{\tfrac12\bigl\|\theta_\star(\hat m) - \theta_\star(q)\bigr\|^2_{H_q}}_{\text{placement at fixed }\hat m}
\;+\; \frac{1}{2T}\operatorname{tr}\bigl(H_q H_{\hat m}^{-1}\bigr),
\end{equation}
with $\E\hat\theta_T = \theta_\star(\hat m)$ and $\operatorname{Cov}(\hat\theta_T) = T^{-1} H_{\hat m}^{-1}$; there is no between-source variance term.
\item[(ii)] \emph{Independent source draws.} If the source--observation pairs are i.i.d.\ with source law $m$ and the stated conditional source-error moments, then, with $\mu_k = \mu_k(m)$,
\begin{align*}
\E R_q(\hat\theta_T) - R_q(\theta_\star(q))
&= \tfrac12\bigl\|\theta_\star(m) - \theta_\star(q)\bigr\|^2_{H_q} + O(T^{-3/2})\\
&\quad + \frac{1}{T}\Bigl[\tfrac12\operatorname{tr}\bigl(H_q H_m^{-1}\Omega_m H_m^{-1}\bigr)
+ \bigl(\theta_\star(m) - \theta_\star(q)\bigr)^{\!\top} H_q\,\beta_m\Bigr],
\end{align*}
with $\Omega_m = \sum_k m_k\bigl(H_\star^k + \mu_k\mu_k^\top\bigr)$ and $\beta_m = H_m^{-1}\sum_k m_k H_\star^k H_m^{-1}\mu_k$; here $\E[\hat\theta_T - \theta_\star(m)] = \beta_m/T + O(T^{-3/2})$, which is nonzero in general (it vanishes when all $H_\star^k$ coincide), and the cross term is not sign-definite.
\end{enumerate}
In both cases the placement term persists as $T$ grows while the remaining term shrinks as $1/T$, which is the ordering tested in \cref{sec:exp-alloc}.
\end{proposition}

\paragraph{Relation to the experiments.} Methods that prescribe source counts sample candidates randomly within each source. If a source is exhausted, its shortfall is redistributed over the remaining candidates. Under the proposition's affine-score and independent-draw assumptions, case (i) applies to quotas fixed independently of fitting outcomes. The pilot-based methods instead use pilot outcomes both to choose the batch quota and to fit the final model. Conditioning on their realized counts therefore does not remove pilot--quota dependence. For these methods, the display motivates the objective but is not an exact conditional finite-sample identity. The independent-reference and shared-preference experiments test this approximation. Margin methods also select within a source using fitted margins, so case (i) with the sources' $H_\star^k$ does not describe them either.

\begin{remark}[Beyond the local regime]
\label{rem:shifted-scope}
For a general non-quadratic risk, extending the calculation requires sufficient smoothness, moment bounds, and control of the estimator's second-order bias and Taylor remainders. The placement contribution is then the exact risk difference $R_q(\theta_\star(m))-R_q(\theta_\star(q))$, rather than the quadratic norm in \cref{eq:shifted}. A Taylor expansion about $\theta_\star(m)$ includes the linear contribution $\nabla R_q(\theta_\star(m))^\top\E[\hat\theta_T-\theta_\star(m)]$ as well as a quadratic term with the deployment Hessian at that point. This linear contribution is $O(1/T)$ when an $O(1/T)$ estimator-bias expansion is justified; no general finite-sample identity or remainder rate is asserted here. In the exact linear-score regime of the proposition, it vanishes under fixed counts and equals $(\theta_\star(m)-\theta_\star(q))^\top H_q\beta_m/T$ up to $O(T^{-3/2})$ under independent source draws. Away from $\theta_\star^k$ the per-source score covariance need not equal $H_\star^k$; the within-source score covariance $V_k$ at $\theta_\star(m)$ then replaces $H_\star^k$ inside $\Omega_m$ in (ii), and $H_{\hat m}^{-1}$ in (i) becomes $H_{\hat m}^{-1}\bigl(\sum_k \hat m_k V_k\bigr)H_{\hat m}^{-1}$. The proposition itself is unpenalized. With ridge $\rho$, the local target is $(H_m+\rho I)^{-1}\sum_km_kH_\star^k\theta_\star^k$ and the sandwich bread is $H_m+\rho I$, so even a common $\rho$ acts differently across allocations. The experiments are therefore penalized plug-in analogues, not exact instances of the display.
\end{remark}

\subsection{A two-source example}
\label{app:worked-example}

This example evaluates \cref{eq:pseudotrue}, \cref{prop:shifted-main} and \cref{prop:optimal-source-iw} in closed form for two scalar sources. All design quantities are treated as known, so it illustrates the fixed-quota results and not the pilot-based procedure of the experiments.

\paragraph{Instance.} Let $K=2$, $d=1$,
\[
(\theta_1,\theta_2)=(1,0),\qquad (H_1,H_2)=(4,1),\qquad (V_1,V_2)=(1,9),\qquad q=(\tfrac12,\tfrac12).
\]
One data model that satisfies \cref{eq:local-source-model}, up to an additive constant in $R_k$, is squared loss on graded preferences $Y=\theta_kz+\eta$ with $z=\pm c_k$ and $\operatorname{Var}(\eta)=\sigma_k^2$, for which $H_k=c_k^2$ and $V_k=c_k^2\sigma_k^2$. The instance is $(c_1,\sigma_1)=(2,\tfrac12)$ and $(c_2,\sigma_2)=(1,3)$: source~1 has well-separated pairs and precise labels, source~2 has close pairs and noisy labels.

\paragraph{The pooled target.} Here $A_m=1+3m_1$, and \cref{eq:pseudotrue} gives $\theta_m=4m_1/(1+3m_1)$. A source enters with its share of curvature rather than its share of labels: at $m=q$ the target is $\theta_q=\tfrac45$, although the two source optima average to $\tfrac12$.

\paragraph{Unweighted fits.} With $H_q=\tfrac52$ and $B_m=9-8m_1$, \cref{eq:deployment-risk} reads
\begin{equation}
\E\!\left[R_q(\hat\theta_m)-R_q(\theta_q)\right]
=\frac{4(2m_1-1)^2}{5(1+3m_1)^2}
+\frac1T\cdot\frac{5(9-8m_1)}{4(1+3m_1)^2}.
\label{eq:worked-risk}
\end{equation}
The placement term vanishes only at $m=q$, whereas the estimation term falls by a factor of $144$ between $m_1=0$ and $m_1=1$. At $m=q$ the risk is $1/T$. For $T\geq95/16$, the minimizer of \cref{eq:worked-risk} and the minimum are
\[
m_1^\star(T)=\frac{16T+155}{32T+60}=\frac12+\frac{125}{32T+60},
\qquad
\frac{4(4T-5)}{T(16T+105)}.
\]
The best unweighted allocation therefore oversamples the high-curvature, low-noise source by an amount of order $T^{-1}$, and its placement error is of order $T^{-2}$.

\paragraph{Exact weighting.} Here $a_k=V_k/H_q$, so $(a_1,a_2)=(\tfrac25,\tfrac{18}5)$, and \cref{eq:optimal-source-iw} gives $m^{\mathrm{IW}\star}=(\tfrac14,\tfrac34)$ with risk $4/(5T)$. The two optimal designs leave $q$ in opposite directions. The weighted design labels more of the noisy source, whose weighted score dominates the variance at the fixed target. The unweighted design labels more of the precise source and accepts a moved target.

\begin{figure}[htbp]
\centering
\includegraphics[width=\linewidth]{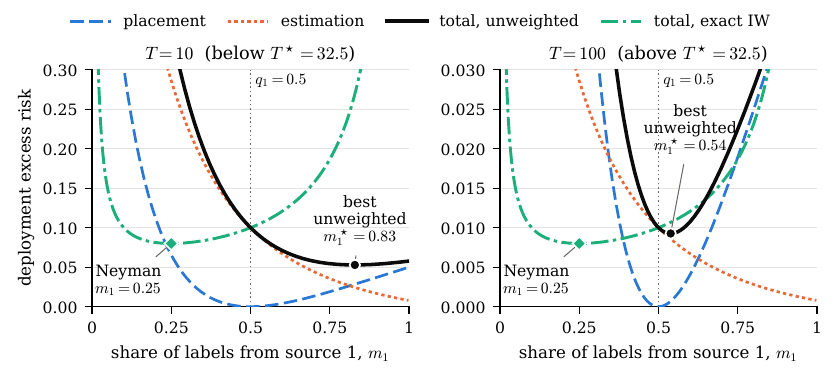}
\caption{Two-source example. Placement term, estimation term and their sum from \cref{eq:worked-risk} for the unweighted fit, and the risk $(2T)^{-1}\sum_kq_k^2a_k/m_k$ of the exactly weighted fit, against the share $m_1$ of labels from source~1 at two budgets. The dotted vertical line is the deployment mixture, the circle the best unweighted allocation, and the diamond the allocation in \cref{eq:optimal-source-iw}. At $T=10$ the circle is lower; at $T=100$ the diamond is lower.}
\label{fig:worked-example}
\end{figure}

\paragraph{Crossover.} The best unweighted allocation has lower risk than every exactly weighted allocation for $T<T^\star=32.5$, and the weighted optimum has lower risk than every unweighted allocation for $T>T^\star$ (\cref{fig:worked-example}). The crossover budget $T^\star$ is a property of these numbers, not a general constant.

\paragraph{When weighting cannot help.} For any $K$ and $d$, \cref{eq:deployment-risk} at $m=q$ equals $(2T)^{-1}\sum_kq_ka_k$, and the risk at \cref{eq:optimal-source-iw} is $(2T)^{-1}(\sum_kq_k\sqrt{a_k})^2$. Their difference is
\begin{equation}
\frac1{2T}\Bigl[\sum_kq_ka_k-\Bigl(\sum_kq_k\sqrt{a_k}\Bigr)^{2}\Bigr]
=\frac1{2T}\operatorname{Var}_q\!\left(\sqrt{a}\right)\geq0,
\label{eq:worked-gap}
\end{equation}
where $\operatorname{Var}_q$ is the variance of $\sqrt{a_k}$ when $k$ is drawn from $q$; the difference equals $1/(5T)$ in the instance. The gain of optimized weighting over unweighted deployment-proportional sampling is thus governed by how much the source noise levels $a_k$ differ. If the $a_k$ are equal on the support of $q$, the allocation in \cref{eq:optimal-source-iw} is $m=q$ with unit weights, which is itself an unweighted design, so no exactly weighted allocation improves on the best unweighted one at any budget.

\subsection{The fitted placement--variance objective}
\label{app:placement-objective}

The placement--variance method in \cref{sec:exp-alloc} minimizes a plug-in estimate of the two terms in \cref{eq:deployment-risk}. The remark below states the objective as implemented. It differs from \cref{prop:shifted-main} in three ways: the source quantities are pilot estimates, the pilot rows retained in the final fit enter the fitted mixture, and the shared ridge penalty changes both the target and the variance.

\begin{remark}[Plug-in Penalized Placement--Variance Objective]
\label{rem:ba-derivation}
Let $n_1$ and $n_2$ be the numbers of pilot and acquired rows used in the final fit, let $\widehat\pi$ be the realized source proportions among those pilot rows, and let $m$ denote the acquired-batch allocation. Define
\[
m^{\mathrm{eff}}=\frac{n_1\widehat\pi+n_2m}{n_1+n_2},\qquad
B_\rho(u)=\sum_k u_k\widehat H_k+\rho I,\qquad
V(u)=\sum_k u_k\widehat V_k,
\]
where $\widehat H_k$ and $\widehat V_k$ are fixed cross-fitted pilot blocks. For inverse penalty $C$ and mean-loss ridge strength $\rho=1/[C(n_1+n_2)]$, set $\widehat G_k=(\widehat H_k+\rho I)\widehat\theta_k^\rho$ from the common-ridge source-center estimates specified in Appendix~\ref{app:a1-tables} and set $\theta_\rho(u)=B_\rho(u)^{-1}\sum_k u_k\widehat G_k$, $\delta(m)=\theta_\rho(m^{\mathrm{eff}})-\theta_\rho(q)$, and $H_q=\sum_kq_k\widehat H_k$. The experimental surrogate is
\begin{align*}
F_\rho(m)
&=-\rho\,\theta_\rho(q)^\top\delta(m)
  +\tfrac12\delta(m)^\top H_q\delta(m)\\
&\quad+\frac{1}{2(n_1+n_2)}\operatorname{tr}\!\left(
H_q B_\rho(m^{\mathrm{eff}})^{-1}V(m^{\mathrm{eff}})
B_\rho(m^{\mathrm{eff}})^{-1}\right),
\end{align*}
where the linear term is required because $\theta_\rho(q)$ minimizes the penalized fitting objective, not the unpenalized deployment risk.  The final line is the sandwich variance; it reduces to the inverse-Fisher expression in \cref{prop:shifted}(i) only in the unpenalized information-equality case. Because the plug-in method reuses pilot outcomes to choose its quota and fit the final model, $F_\rho$ is an adaptive design objective, not an exact conditional finite-sample risk identity. The same pilot blocks, ridge value, and ridge map are used across methods and in both the objective and its derivative.
\end{remark}
\subsection{An exact two-stage identity for affine scores}
\label{app:two-stage-affine}

Under the quadratic-risk, affine-score model of
\cref{eq:local-source-model}, conditioning on the pilot allows arbitrary
pilot-dependent quotas. The conditional mean retains the realized pilot
score.

Fix a finite-dimensional parameter space, source parameters $\theta_k$,
symmetric positive-definite matrices $H_k$, and noise covariances $V_k$.
The deployment mixture $q$ is fixed, with
$H_q=\sum_kq_kH_k$ and
$\theta_q=H_q^{-1}\sum_kq_kH_k\theta_k$.
Let $\mathcal G$ contain the entire pilot, any validation data used for
model selection, and the randomization used to choose the second-stage
quotas. The $n_{0k}$ retained pilot observations have affine scores
$H_k(\theta_k-\theta)+\varepsilon_{0ki}$.
Given $\mathcal G$, choose integer counts $n_{1k}$ and draw a fresh batch
with mutually independent errors $\varepsilon_{1ki}$ satisfying
\[
 \mathbb E[\varepsilon_{1ki}\mid\mathcal G]=0,
 \qquad
 \operatorname{Cov}(\varepsilon_{1ki}\mid\mathcal G)=V_k.
\]
Thus source allocation may depend arbitrarily on pilot outcomes, but the
within-source outcome law in the fresh batch is unchanged.
All counts below are finite. The nonnegative coefficients $c_{0k},c_{1k}$,
the symmetric positive-semidefinite ridge matrix $\Lambda$, and its center
$\vartheta$ are $\mathcal G$-measurable. Coefficients include any
normalization of the fitting objective. Let $\hat\theta$ solve
\begin{equation}
 0=\sum_{h=0}^1\sum_k c_{hk}\sum_{i=1}^{n_{hk}}
       \{H_k(\theta_k-\hat\theta)+\varepsilon_{hki}\}
       -\Lambda(\hat\theta-\vartheta).
 \label{eq:adaptive-affine-ee}
\end{equation}
Define the following $\mathcal G$-measurable quantities:
\begin{align}
 t_k&=n_{0k}c_{0k}+n_{1k}c_{1k}, &
 B&=\sum_k t_kH_k+\Lambda,\nonumber\\
 \bar\theta&=B^{-1}\left(\sum_k t_kH_k\theta_k+\Lambda\vartheta\right), &
 U_0&=\sum_k c_{0k}\sum_{i=1}^{n_{0k}}\varepsilon_{0ki},\nonumber\\
 u&=B^{-1}U_0, &
 C_1&=B^{-1}\left(\sum_k n_{1k}c_{1k}^2V_k\right)B^{-1}.
 \label{eq:adaptive-affine-definitions}
\end{align}

\begin{proposition}[Conditional risk with pilot reuse]
\label{prop:adaptive-affine}
Assume $B\succ0$ almost surely and that the displayed quantities have
finite second moments. Then
\begin{align}
 \mathbb E[\hat\theta\mid\mathcal G]&=\bar\theta+u,
 &\operatorname{Cov}(\hat\theta\mid\mathcal G)&=C_1,
 \label{eq:adaptive-affine-moments}\\
 \mathbb E[R_q(\hat\theta)-R_q(\theta_q)\mid\mathcal G]
 &=\frac12\|\bar\theta-\theta_q+u\|_{H_q}^2
   +\frac12\operatorname{tr}(H_qC_1).
 \label{eq:adaptive-affine-risk}
\end{align}
Writing $d=\bar\theta-\theta_q$, the unconditional risk equals
\begin{equation}
 \frac12\mathbb E\|d\|_{H_q}^2
 +\mathbb E[d^\top H_qu]
 +\frac12\mathbb E\|u\|_{H_q}^2
 +\frac12\mathbb E\operatorname{tr}(H_qC_1).
 \label{eq:adaptive-affine-expanded}
\end{equation}
In particular, the middle cross term need not vanish or be nonnegative.
Equivalently, with $\mu=\bar\theta+u$,
\begin{align}
 \mathbb E\hat\theta-\theta_q&=\mathbb E\mu-\theta_q,\nonumber\\
 \operatorname{Cov}(\hat\theta)&=\mathbb E C_1+
                  \operatorname{Cov}(\mu),\nonumber\\
 \mathbb E[R_q(\hat\theta)-R_q(\theta_q)]
 &=\frac12\|\mathbb E\mu-\theta_q\|_{H_q}^2
   +\frac12\operatorname{tr}\{H_q[\mathbb E C_1+
                  \operatorname{Cov}(\mu)]\}.
 \label{eq:adaptive-affine-total}
\end{align}
\end{proposition}

\begin{proof}
Solving the affine equation gives
$\hat\theta=\bar\theta+u+B^{-1}U_1$, where
$U_1=\sum_k c_{1k}\sum_i\varepsilon_{1ki}$.
Conditional independence gives $\mathbb E[U_1\mid\mathcal G]=0$ and
$\operatorname{Cov}(U_1\mid\mathcal G)=\sum_k n_{1k}c_{1k}^2V_k$.
The conditional moments follow. Since
$R_q(\theta)-R_q(\theta_q)=\tfrac12\|\theta-\theta_q\|_{H_q}^2$,
conditional squared bias plus variance proves
\cref{eq:adaptive-affine-risk}. Expansion and expectation give
\cref{eq:adaptive-affine-expanded}; the laws of total expectation and total
covariance give \cref{eq:adaptive-affine-total}.
\end{proof}

\paragraph{Ridge and source-weighting specializations.}
For an unweighted mean-loss fit, $c_{0k}=c_{1k}=1/N$,
$N=\sum_k(n_{0k}+n_{1k})$, so $t_k=(n_{0k}+n_{1k})/N$.
With ridge $\Lambda=\rho I$ and center zero, $\bar\theta$ is the usual
penalized mixture target. Its displacement can be separated algebraically:
\begin{equation}
 d=B^{-1}\left\{\sum_k t_kH_k(\theta_k-\theta_q)
                         +\Lambda(\vartheta-\theta_q)\right\}.
 \label{eq:adaptive-affine-displacement}
\end{equation}
This separates the source-mixture contribution from ridge shrinkage before
adding the realized pilot contribution $u$.

For realized-frequency source IW, take
$c_{0k}=c_{1k}=q_k/(n_{0k}+n_{1k})$ on the positive-$q$ support, with positive
total counts there and zero coefficients otherwise. Then $t_k=q_k$,
$B=H_q+\Lambda$, and
$d=(H_q+\Lambda)^{-1}\Lambda(\vartheta-\theta_q)$.
When $\Lambda=0$, the population part is exactly $\theta_q$, but the
unconditional bias is $\mathbb E[H_q^{-1}U_0]$.
It need not be zero because the final source counts, and hence the
coefficients multiplying pilot errors, depend on those errors.
Conditioning only on the realized quotas does not remove this dependence.

\paragraph{A finite counterexample to adaptive IW unbiasedness.}
Let $K=2$, $q_1=q_2=1/2$, $H_1=H_2=V_1=V_2=1$,
$\theta_1=\theta_2=0$, and no ridge. Observe one independent Rademacher
pilot error from each source, $X_1,X_2\in\{-1,1\}$. Acquire one fresh
independent Rademacher error $Z$ from source 1 if $X_1=1$, and from source 2
otherwise. The realized-frequency IW estimator is
\[
 \hat\theta=
 \begin{cases}
  (1+Z)/4+X_2/2,&X_1=1,\\
  -1/2+(X_2+Z)/4,&X_1=-1.
 \end{cases}
\]
Thus $\mathbb E\hat\theta=(1/2)(1/4)+(1/2)(-1/2)=-1/8$,
although all source targets agree and $t=q$. The bias is entirely due to pilot-dependent weighting of reused observations, not placement error. It is an instance of the adaptive-sampling identity $\operatorname{Bias}(\hat\mu_k)=-\operatorname{Cov}(\hat\mu_k,N_k)/\E N_k$ \citep{bowden2017unbiased,shin2019bias}: for the source-1 sample mean $\hat\mu_1$ and its final count $N_1$, $\operatorname{Cov}(\hat\mu_1,N_1)=3/8$ and $\E N_1=3/2$, so $\hat\mu_1$ has bias $-1/4$, which the weight $q_1=1/2$ turns into $-1/8$.
\paragraph{Fresh-only fitting.}
If pilot observations choose the design but are excluded from the final
estimating equation, $c_{0k}=0$ and $u=0$.
With $c_{1k}=q_k/n_{1k}$ and positive batch counts on the deployment
support, the unpenalized estimator is conditionally unbiased for $\theta_q$
even when quotas depend on pilot outcomes. Its exact covariance conditional
on the pilot is
$H_q^{-1}(\sum_k q_k^2V_k/n_{1k})H_q^{-1}$.
This describes a different fitting protocol and does not establish
unbiasedness for the experiments that retain pilot rows.

The identity is not a computable risk estimate because $U_0$ depends on
unknown source parameters. It assumes fixed source curvature, affine
scores and the stated fresh-batch conditional law; replacing these
population quantities by cross-fitted estimates does not make it exact
for logistic fitting. Outcome-dependent within-source sampling,
within-batch adaptation and sampling without replacement require different
conditional means and covariances. Pilot-selected ridge is already
allowed through $\mathcal G$.

\section{Proofs}
\label{app:proofs}
\input{proofs_detail}

\clearpage
\section{Additional Results and Experimental Details}
\label{app:tables}
\suppressfloats[t]

\begin{figure}[htbp]
  \centering
  \includegraphics[width=\linewidth]{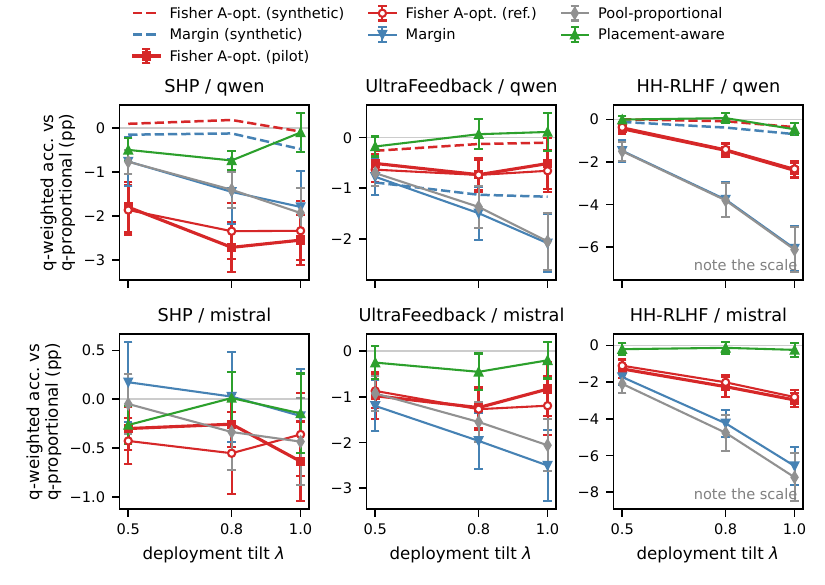}
  \caption{Multi-encoder deployment-shift accuracy relative to the
  deployment-proportional ($q$-proportional) acquired-batch baseline. Means
  over $20$ paired seeds with 95\% $t$ intervals, averaging the two targets within
  seed. The plotted runs also underlie \cref{tab:alloc}. Solid lines use observed labels; dashed lines in the Qwen row use
  labels regenerated from one shared preference vector. ``Placement-aware''
  denotes the local placement design used in this broader comparison.}
  \label{fig:alloc}
\end{figure}

\input{sections/allocation_details}

\subsection{Calibration and Penalty-Selection Robustness}
\label{app:calib-robust}

We conduct two follow-up analyses specified before their outcomes at $\lambda=.8$: temperature calibration of the original fits and a full repetition with a different ridge-selection metric. The original results remain primary. Losses recomputed from validation and evaluation predictions for eight methods agree with the original values within $4.1\times10^{-7}$. Calibration comparisons enumerate all $2^{20}$ paired sign patterns, with BH correction over three loss comparisons per dataset and temperature variant.

\paragraph{Constant baseline and temperature calibration.}
Each of the eight HH methods evaluated here has mean raw deployment log loss above $\ln2$. Three seeds have target-averaged losses above one, while armwise median losses are $0.66$--$0.70$. Opt-IW lowers raw loss in $17$ of $20$ seeds (median reduction $.0131$), but the three large losses reverse its mean advantage (mean reduction $-.0299$). These are distinct summaries of the original protocol's performance.

For each model we fit one positive temperature on the $330$-row pilot validation fold, never on the evaluation set, by bounded scalar optimization over $\log\tau\in[-4,4]$ \citep{guo2017calibration}. The primary calibration objective averages sourcewise validation log losses using $q$, renormalized over sources present in that fold; the sensitivity variant uses the unweighted validation mean. Positive temperature preserves binary accuracy. Across the eight HH arms, median temperatures under the primary variant range from $1.3$ to $3.1$; some fits reach the upper bound $\tau=e^4\approx54.6$. All eight armwise mean calibrated HH losses lie below $\ln2$, at $.6648$--$.6885$; this is not a statement about every individual fit.

The HH Opt-IW--Pool-IW loss reduction is positive under both variants: $+.0098$ with $q$-weighted validation ($19/20$ seeds; BH $p=.000183$) and $+.0052$ with unweighted validation ($15/20$; BH $p=.0163$). The unweighted variant gives significant Opt-IW gains over Pool-IW on all three datasets, whereas UF is nonsignificant under the primary calibration variant. SHP's placement--variance gain is also variant-dependent: $+.0023$ (BH $p=.584$) versus $+.0110$ (BH $p<10^{-5}$). The primary calibrated SHP count-matching advantage is not significant after the declared correction ($.0107$ reduction relative to Opt-IW; BH $p=.0579$); the unweighted variant favors count matching significantly on SHP and HH. \Cref{tab:r3-loss} reports all three contrasts under both variants.

\paragraph{Penalty selected by validation log loss.}
The alternative protocol selects one shared ridge parameter per comparison by unweighted mean validation log loss instead of validation accuracy on the same pool-proportional fold. This changes the pilot fits, design quantities, acquired labels, and final fits, so it is a full protocol variant. Opt-IW improves both endpoints over Pool-IW on SHP/UF/HH (loss $+.0390/+.0563/+.0140$; accuracy $+3.27/+3.02/+1.45$ points), and placement--variance improves both endpoints over sandwich on all three. All twelve component tests survive the six-test BH families. Feasible count matching significantly improves SHP accuracy and UF loss and accuracy over Opt-IW; the other three contrasts are nonsignificant. All $21$ valid HH armwise mean losses are below $\ln2$ ($.6562$--$.6892$). These results establish sensitivity to penalty selection rather than isolating a single calibration or acquisition mechanism.

\paragraph{Weighting and feasible counts.}
Comparing the pool-proportional fits with and without realized-frequency weights gives accuracy changes of $-2.08$, $-0.78$, and $+2.74$ points on SHP/UF/HH. The corresponding loss reductions are $-.0221$, $+.0061$, and $+.0668$; the HH loss contrast has unadjusted $p=.0508$. These are descriptive comparisons without a confirmatory multiplicity family. Weighting effects depend on the dataset. The retained pilot also limits count matching: exact final counts require $Nq_k\geq n_{0k}$ in every source, together with integer and pool-cap feasibility. With loss-selected ridge, exact matching is infeasible in all $120$ seed--target combinations at $\lambda=.8$; median final-mixture $\ell_1$ distances to $q$ are $.590/.465/.113$ on SHP/UF/HH. The count rule does not depend on $C$, and each allocation attains the closest feasible integer mixture. This baseline remains important when exact matching is unavailable (\cref{app:repro}).
\begin{table}[t]
\centering
\caption{Source-study robustness at $\lambda=.8$: positive entries are mean deployment log-loss reductions for the first method. Each mean averages two targets within each of $20$ seeds. Stars use exact paired sign-flip tests: three loss contrasts per dataset and temperature variant, and six loss/accuracy tests per dataset for the ridge rerun. The original protocol remains primary (\cref{tab:a1-main}).}
\label{tab:r3-loss}
\small
\setlength{\tabcolsep}{0pt}
\begin{tabular*}{\linewidth}{@{\extracolsep{\fill}}llrrr@{}}
\toprule
Protocol & Contrast & SHP & UF & HH-RLHF \\
\midrule
$q$-weighted temperature & Opt-IW $-$ Pool-IW & $+0.0277^*$ & $+0.0168$ & $+0.0098^*$ \\
$q$-weighted temperature & Opt-IW $-$ feasible count match & $-0.0107$ & $-0.0143$ & $-0.0020$ \\
$q$-weighted temperature & Placement--variance $-$ sandwich & $+0.0023$ & $-0.0044$ & $+0.0015$ \\
\addlinespace
Unweighted temperature & Opt-IW $-$ Pool-IW & $+0.0233^*$ & $+0.0318^*$ & $+0.0052^*$ \\
Unweighted temperature & Opt-IW $-$ feasible count match & $-0.0017^*$ & $-0.0001$ & $-0.0044^*$ \\
Unweighted temperature & Placement--variance $-$ sandwich & $+0.0110^*$ & $+0.0039$ & $+0.0026$ \\
\addlinespace
Loss-selected ridge & Opt-IW $-$ Pool-IW & $+0.0390^*$ & $+0.0563^*$ & $+0.0140^*$ \\
Loss-selected ridge & Opt-IW $-$ feasible count match & $-0.0012$ & $-0.0087^*$ & $+0.0003$ \\
Loss-selected ridge & Placement--variance $-$ sandwich & $+0.0136^*$ & $+0.0040^*$ & $+0.0025^*$ \\
\bottomrule
\end{tabular*}
\end{table}

\subsection{A Controlled Evaluation of the Joint Proposal}
\label{app:bridge}

We evaluate a finite-pool implementation based on \cref{eq:joint-optimal-proposal} on UltraFeedback truthfulness, using adapted mean-pooled features, deployment $q=0.2\pi+0.8\delta_{\text{ultrachat}}$, a common rank-$64$ space for design and fitting, budgets $T\in\{2000,10000\}$, and ten paired seeds. Disjoint history supplies the basis and plug-in outcome models; its labels do not enter the final fit and its cost is common to all arms. The score averages all three ternary outcomes under per-source history models and evaluates the full fitted-parameter score at the pooled history fit. Candidate labels do not enter selection. Five arms compare deployment sampling, source-only IW, pair-only IW with $q$-based integer source quotas, joint IW, and the same joint selection fitted unweighted.

The finite-pool deployment mass is $f_i=q_k/N_k$, where $N_k$ is the number of eligible acquisition-pool pairs in source $k$. For joint sampling, mix $h^\star$ with $f$ at $\epsilon=.1$ before extracting source quotas and within-source sampling scores. Source-only uses the centered fixed-stratum criterion; joint uses the mixed iid proposal's source marginal. Capped integer quotas replace random iid source counts. The priority sizes are $x_i=h_{\epsilon,i}$ for joint sampling, $x_i=\sqrt{a_i}$ for pair-only sampling, and $x_i=1$ for deployment sampling and source-only IW, with plug-in $a_i=a(k,z_i)$ from \cref{eq:joint-local-value}. Draw independent $U_i\sim\mathrm{Uniform}(0,1)$ across pool rows, shared across paired arms and budgets. Within each source, retain the $n_k$ largest $x_i/U_i$ and let $\tau_k$ be the next priority. In weighted arms, selected rows receive raw weight $f_i/\min(1,x_i/\tau_k)$ \citep{duffield2005priority}. Conditioning on the other units' priorities gives the leave-one-out threshold identity for unbiased unnormalized totals. It is not a conditional-unbiasedness statement given the global observed threshold. The fit normalizes weights to mean one and uses ridge $10^{-4}$ on reward parameters; it therefore uses a self-normalized objective. The iid optimality claim does not automatically transfer to this quota-constrained implementation.

At $T=2000$, joint improves deployment log loss over deployment sampling by $.0057$ on average ($10/10$ seeds) and over source-only by $.0056$ ($10/10$). At $T=10000$ the gains are $.0011$ and $.0009$ ($9/10$ each). Pair-only has similar mean loss to joint, so the experiment does not establish an additional gain from coupling the two choices. On identical joint-selected labels, weighting improves loss by $.0024$ at $T=10000$ ($10/10$), but does not improve mean accuracy. All $100$ fits satisfy the optimizer's convergence criterion, and the weighted and unweighted methods use identical selected examples in all $20$ paired comparisons. These counts are descriptive and conditional on one corpus, representation, history block, and deployment mixture.

The reported information proxy uses model-Fisher curvature and squared-weight observed-score outer products at each arm's fitted parameter. It is an iid sandwich-style approximation, without fixed-quota or without-replacement covariance corrections, and is not used for inference or as a pre-query prediction. In the joint-versus-deployment comparison its mean decreases from $2.02\times10^{-2}$ to $1.53\times10^{-2}$ at $T=2000$, alongside the loss improvement; it does not reproduce the ordering of all five arms. Joint ESS is about $.81$ of the batch size, and the mean per-seed maximum normalized weight is approximately $4.6$/$5.2$ at the two budgets.

\begin{figure}[htbp]
\centering
\includegraphics[width=\linewidth]{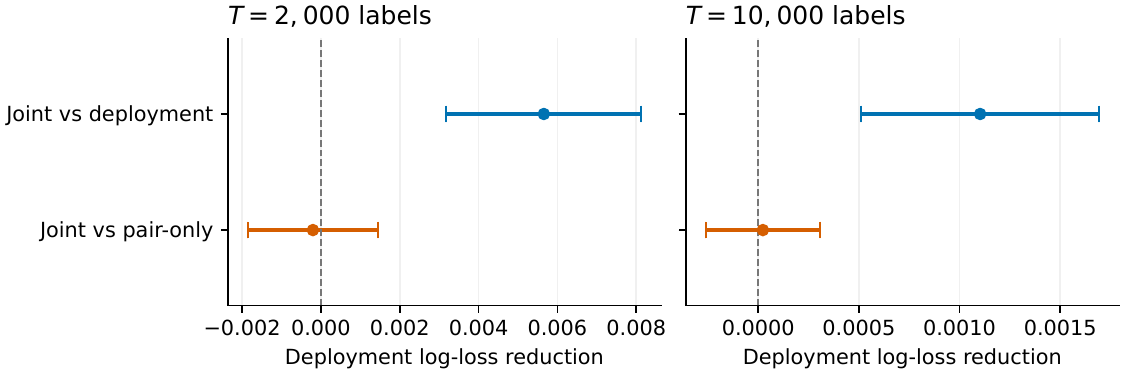}
\caption{Joint-design comparisons on the UltraFeedback bridge study. Positive deployment log-loss reductions favor joint importance weighting over the named comparator. Dots are means over ten paired seeds; bars are pointwise $95\%$ Student-$t$ intervals for within-seed differences, not multiplicity-adjusted intervals. The panels use different horizontal scales. The paired results show gains over deployment sampling but no demonstrated additional gain over pair-only weighting; an interval containing zero does not establish equivalence. Joint and pair-only proposals also differ in their defensive-mixture settings, so this is not an isolated coupling ablation.}
\label{fig:joint-comparisons}
\end{figure}

\Cref{fig:joint-comparisons} displays the paired loss contrasts and their uncertainty.

\subsection{Batch-Level Nuisance Information Check}
\label{app:tieschur}

For adapted truthfulness and both UltraChat pooling settings, we evaluate summed joint information at a common history reference on the rank-$64$ support, with one shared tie parameter. The $299$ reconstructed batches agree with the original mean and median absolute pilot margins and tie fractions; these summaries do not establish that every selected example is identical. We compare fixed-$\nu$ information with the batch Schur complement and with a variant adding history-derived information only to the tie-parameter block. This augmentation does not include the full history-plus-batch information.

Across individual batches, the batch-only correction removes up to $27.61\%$ of the trace from peak/off-center bands and up to $.760\%$ from zero-margin bands. The history-augmented maximum is $10.20\%$. Finite-width zero bands have small but nonzero cross-information at the shared reference. Nevertheless, none of the $716$ evaluable zero-versus-peak trace or minimum-eigenvalue comparisons reverses. Four comparisons are unavailable because the original adapted $T=2000$, seed-$8$ pilot-peak arm was absent when the pilot estimate was below $3$; the theoretical scalar optimum there is zero margin. These entries share batches across criteria and are not independent replications. The diagnostic provides no evidence that nuisance-induced reversals of these rankings explain the selector results; it does not rule out other nuisance effects on predictive risk.

\subsection{Additional allocation checks}
\label{app:allocation-checks}

\paragraph{An exploratory scalar diagnostic.}\label{sec:exp-diag}
We tested whether a scalar summary of pilot geometry could predict the benefit
of margin-based sampling. On projected SHP/Qwen pair features, let $r$ be the
projection rank and $\alpha$ the pilot share. The proposed score was
\[
R_F(r)=\frac{r}{\alpha^{-1}+(r-1)\eta/
  \{\alpha\eta+(1-\alpha)\chi\rho\}}.
\]
Here $S=\mathbb E_{\rm pilot}[zz^\top]$, $u$ is the normalized pilot fit,
$P=I-uu^\top$, and $w(t)=\sigma(t)(1-\sigma(t))$, where $\sigma(t)=(1+e^{-t})^{-1}$ is the logistic sigmoid.
Writing $S_\perp=PSP$ and
$H_\perp=P\mathbb E_{\rm pilot}[w(z^\top\hat\theta)zz^\top]P$,
we set $\eta=4\operatorname{tr}(H_\perp)/\operatorname{tr}(S_\perp)$.
For a candidate band $B$ of smallest absolute fitted margins,
$\chi=4\mathbb E_B[w(z^\top\hat\theta)]$ and
$\rho=\lambda_{\min}(S_\perp^{-1/2}P\mathbb E_B[zz^\top]P
S_\perp^{-1/2})$, restricted to the positive support of $S_\perp$.
These are pilot estimates. The score was designed as a proxy for the ratio of passive to active parameter error, so values above one were read as favoring acquisition from the band; by its form, it exceeds one exactly when $\eta<\chi\rho\{1-1/(\alpha r)\}$, which requires $r>1/\alpha$. It is an empirical heuristic, not a risk
identity or a premise of our full-matrix allocation results.

We report the common-truth subset of a semi-synthetic experiment,
where the quadratic error has an unambiguous target. It comprises $540$ trials:
$r\in\{16,32\}$, $\alpha\in\{0.2,0.33,0.5\}$, band fractions
$\{0.15,0.4,1\}$, and $30$ seeds, with budget $4{,}000$, signal norm $1.5$,
and a $25\%$ row-random test split. Both arms reuse the pilot; active completion
samples without replacement from the band, and passive completion uses the
remaining pool. With the known common truth $\theta_\star$ and test Fisher
matrix $H_{\rm test}$, define
$Q(\theta)=\tfrac12\|\theta-\theta_\star\|_{H_{\rm test}}^2$.
The score exceeds one in $311$ trials, but its Spearman correlation with
$Q(\hat\theta_{\rm passive})/\max\{Q(\hat\theta_{\rm active}),10^{-12}\}$
is negative in all six rank/pilot-share strata ($-0.614$ to $-0.335$).
We therefore do not use this score for acquisition. This check concerns
quadratic parameter error on projected features, not predictive log loss or
prompt-disjoint generalization.

\paragraph{Target-map comparison (\cref{sec:exp-alloc}).} For every allocation method with a known source mixture $m$ (pool-proportional and the pilot Fisher A-optimal design; deployment-proportional is the reference against which gaps are measured), we compute the theory's pseudo-true $\theta_\star(m)$ of \cref{eq:pseudotrue} from per-source reference fits and Fisher blocks estimated on the held-out reference block (rank-$64$ projection), score it on the $q$-weighted test metric, and compare the calculated and observed gaps. Over $42$ (setting, target, $\lambda$, method) points spanning both datasets and encoders, their Spearman correlation is $+0.75$ (Pearson $+0.76$). These points share fitted models and evaluation data. An exploratory permutation reference, shuffling predicted gaps within each dataset--encoder cell, gives one-sided $p\approx10^{-4}$ for positive pooled Spearman association ($200{,}000$ permutations per random-number seed, two seeds). Qwen gives correlation $+0.79$ with matching signs at all $18$ points, while Mistral gives $+0.55$ with matching signs at $9$ of $24$ points. Within Mistral, the correlation is $+0.76$ on UltraFeedback and $-0.17$ on SHP. The coefficients never use labels from the evaluated acquisitions, but translating them into metric gaps uses the common labeled test block. The construction is therefore a retrospective test of the target map, not a prospective label-free forecast. We exclude six SHP/Qwen AskHR points because one or more sources have fewer than the required $800$ reference pairs.

\paragraph{Budget and tilt robustness (\cref{sec:exp-alloc}).} \Cref{tab:alloc,tab:robust} cover the allocation experiment on the SHP, UltraFeedback, and HH-RLHF Qwen settings to budgets $T \in \{1, 2, 4, 10\}$k at the main tilts, and on the first two to mild tilts $\lambda \in \{0.1, 0.25\}$ at $T = 4$k ($20$ paired seeds throughout). On HH-RLHF the loss from pool-proportional or global-margin acquisition on the harmlessness target at full tilt stays between $9.7$ and $12.0$ points at every budget, and the reference-fit placement-aware design stays within $0.6$ points of the baseline at every budget.

\paragraph{Additional robustness checks (\cref{sec:exp-alloc}).} Clipping and square-root transformations of nominal Pool-IW weights do not change the qualitative result: self-normalized, clipped (weights capped at $10$), and flattened (square-root) variants span $-7.0$ to $-0.8$, $-7.0$ to $-0.7$, and $-7.0$ to $-0.0$ points against deployment-proportional acquisition. Clipping and flattening change the target and are therefore variance--bias ablations rather than exact importance weighting. On HelpSteer3/mistral the per-source reference fits contain fewer than the usual $800$ pairs for its four coarse domains, so the corresponding reference-based allocation results are interpreted qualitatively.

\paragraph{Compensated mixture and misestimated $q$ (\cref{sec:exp-alloc}).} A compensated method requests phase-two mixture $m=(q-\alpha_{\rm fit}\pi)/(1-\alpha_{\rm fit})$, where $\alpha_{\rm fit}=n_1/(n_1+n_2)=990/3{,}670$ is the fraction of rows in the final fit that come from the pilot portion. This idealized mixture lies in the simplex only when $q_k\geq\alpha_{\rm fit}\pi_k$ for every source. When exact matching is infeasible, we use the closest feasible mixture based on the realized pilot counts. At mild tilt the total pilot-plus-batch mixture equals $q$ up to integer and pool-cap constraints; at stronger tilts the method uses the closest reachable mixture and we report its realized $\ell_1$ discrepancy. Two additional final-$q$ constructions show no consistent gain on SHP and UltraFeedback. On HH-RLHF at full tilt toward harmlessness, however, the exact final-$q$ constructions gain $1.15$ points when the pool-proportional pilot is pruned and the shared ridge is retained ($p=2.4\times10^{-7}$), and $1.63$ points when the pilot itself is drawn from $q$ and its ridge is selected separately ($p=0.012$). The pilot can therefore matter when its source mixture differs strongly from $q$. Sampling at a misestimated $\hat q=(1-\epsilon)q+\epsilon\pi$ ranges from $-0.4$ to $+0.6\pp$ at $\epsilon=0.1$ and $-0.4$ to $+0.3$ at $\epsilon=0.3$ against the specified-$q$ batch. These are local perturbations around the specified $q$, not evidence for arbitrary deployment-mixture error.

\begin{table}[ht]
\centering
\caption{Budget and tilt robustness: deployment-weighted accuracy relative to
deployment-proportional acquisition, in percentage points. Each budget row gives
the range over two targets and three tilts; each $\lambda$ row uses $T=4$k
and two targets at two mild tilts. These ranges are descriptive, not confidence
intervals. The reference-fit Fisher column is omitted for
width. The seven methods appear in two blocks
with shared row labels. The $T=4$k rows at the main tilts are already reported
in \cref{tab:alloc} and are not repeated here.}
\label{tab:robust}
\footnotesize
\setlength{\tabcolsep}{0pt}
\begin{tabular*}{\linewidth}{@{\extracolsep{\fill}}lllll@{}}
\toprule
Setting & Fisher A-opt. & Margin & $q$-restr.\ margin & Pool-prop. \\
\midrule
SHP/qwen, $T{=}1$k & $-3.5$ to $-1.2$ & $-3.5$ to $-0.1$ & $-0.4$ to $+0.3$ & $-3.9$ to $-0.3$ \\
SHP/qwen, $T{=}2$k & $-3.4$ to $-1.2$ & $-3.4$ to $-0.7$ & $-0.3$ to $+0.1$ & $-3.2$ to $-0.4$ \\
SHP/qwen, $T{=}10$k & $-2.7$ to $-1.2$ & $-1.6$ to $+0.2$ & $-0.4$ to $+0.4$ & $-2.0$ to $+0.2$ \\
SHP/qwen, $\lambda{\in}\{0.1,0.25\}$ & $-1.3$ to $-0.4$ & $-0.4$ to $-0.1$ & $-0.3$ to $+0.0$ & $-0.3$ to $+0.1$ \\
UF/qwen, $T{=}1$k & $-2.0$ to $-0.1$ & $-5.1$ to $-1.3$ & $-0.9$ to $+0.5$ & $-3.0$ to $-0.2$ \\
UF/qwen, $T{=}2$k & $-1.5$ to $-0.2$ & $-4.5$ to $-1.3$ & $-0.5$ to $+0.4$ & $-2.7$ to $-0.3$ \\
UF/qwen, $T{=}10$k & $-1.3$ to $+0.2$ & $-1.6$ to $+0.0$ & $-0.1$ to $+0.5$ & $-1.9$ to $-0.0$ \\
UF/qwen, $\lambda{\in}\{0.1,0.25\}$ & $-0.8$ to $-0.2$ & $-0.6$ to $-0.3$ & $-0.2$ to $-0.1$ & $-0.4$ to $-0.0$ \\
HH/qwen, $T{=}1$k & $-2.5$ to $-0.7$ & $-12.0$ to $-0.9$ & $-2.5$ to $-0.1$ & $-11.5$ to $-0.4$ \\
HH/qwen, $T{=}2$k & $-2.2$ to $-0.3$ & $-10.6$ to $-0.0$ & $-2.1$ to $+0.2$ & $-10.4$ to $-0.3$ \\
HH/qwen, $T{=}10$k & $-3.9$ to $-0.2$ & $-9.7$ to $-0.6$ & $-0.9$ to $+0.1$ & $-10.0$ to $-0.6$ \\
\midrule
Setting & Placement-aware & Placement-aware (reference) & Nominal Pool-IW ($q/\pi$) \\
\midrule
SHP/qwen, $T{=}1$k & $-4.0$ to $-1.9$ & $-1.3$ to $-0.7$ & $-9.6$ to $-1.8$ \\
SHP/qwen, $T{=}2$k & $-1.8$ to $-0.8$ & $-1.5$ to $+0.1$ & $-9.6$ to $-1.7$ \\
SHP/qwen, $T{=}10$k & $-0.8$ to $-0.3$ & $-0.5$ to $-0.0$ & $-5.3$ to $-0.7$ \\
SHP/qwen, $\lambda{\in}\{0.1,0.25\}$ & $-0.4$ to $-0.1$ & $-0.3$ to $-0.0$ & $-0.6$ to $+0.1$ \\
UF/qwen, $T{=}1$k & $-1.3$ to $+0.2$ & $-0.6$ to $+0.4$ & $-9.4$ to $-1.6$ \\
UF/qwen, $T{=}2$k & $-1.1$ to $+0.1$ & $-0.3$ to $+0.0$ & $-6.8$ to $-0.8$ \\
UF/qwen, $T{=}10$k & $-0.2$ to $+0.6$ & $-0.2$ to $+0.5$ & $-5.6$ to $-1.1$ \\
UF/qwen, $\lambda{\in}\{0.1,0.25\}$ & $-0.3$ to $-0.2$ & $-0.3$ to $-0.2$ & $-0.5$ to $-0.1$ \\
HH/qwen, $T{=}1$k & $-1.1$ to $+0.5$ & $-0.4$ to $+0.5$ & $-1.4$ to $-0.3$ \\
HH/qwen, $T{=}2$k & $-0.3$ to $+0.1$ & $-0.1$ to $+0.3$ & $-1.1$ to $-0.2$ \\
HH/qwen, $T{=}10$k & $-0.2$ to $+0.1$ & $-0.6$ to $+0.2$ & $-2.5$ to $-0.7$ \\
\bottomrule
\end{tabular*}
\end{table}

\paragraph{Per-source Fisher geometry.} On SHP/Qwen features, the top-$64$
Fisher subspaces of the eight largest sources have pairwise mean squared
canonical correlations of $0.47$--$0.67$ (mean $0.57$). The random-subspace
baseline is $64/3584=0.018$, while identical subspaces give one. Thus source
information differs in direction as well as scale. The full-matrix target map
in \cref{eq:pseudotrue} retains these differences. This geometric observation
does not by itself identify the cause of the scalar diagnostic's failure.

\subsection{LoRA Reward-Model Evaluation}
\label{app:lora}
\input{sections/lora_details}

\subsection{Size of the scalar information advantage}
\label{app:peak-advantage}
\begin{figure}[htbp]
\centering
\includegraphics[width=\linewidth]{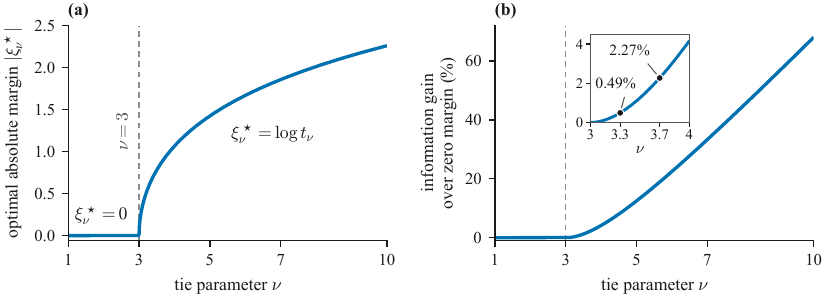}
\caption{Analytical consequences of the fixed-$\nu$ Rao--Kupper model.
\textbf{(a)} The optimal absolute margin from \cref{eq:rk-peak} is zero up to $\nu=3$ and increases continuously above the transition.
\textbf{(b)} The relative scalar information gain from \cref{eq:peak-curvature-ratio} is initially small: approximately $0.49\%$ at $\nu=3.3$ and $2.27\%$ at $\nu=3.7$ (inset, marked points). These are exact model calculations with feature geometry fixed, not empirical accuracy gains or upper bounds on multidimensional acquisition performance.}
\label{fig:peak-advantage}
\end{figure}
The location of the information maximum changes at $\nu=3$, but the gain over zero margin has no discontinuous jump. In fact,
$\lambda_\nu(\xi_\nu^\star)/\lambda_\nu(0)-1=(\nu-3)^2/[8(\nu-1)]$ for $\nu>3$.
\Cref{fig:peak-advantage} makes this distinction visible. It helps interpret why crossing the scalar threshold alone is weak evidence for a practically useful selection rule. The calculation holds $\nu$ fixed and does not incorporate nuisance estimation, feature norms, coverage or finite-pool constraints.

\subsection{Tie Regimes and Acquisition Results}
\label{app:ties}
\paragraph{Which datasets record direct ties.} Direct tie outcomes appear in the Chatbot Arena vote sets, MultiPref, and the chess collection. Other surveyed preference releases either omit ties after processing or encode a different construct. HelpSteer3, for example, marks $2{,}257$ of $40{,}476$ comparisons with zero overall preference, but individual raters have no zero option; every zero is a split panel of forced choices. We therefore treat these outcomes as panel disagreement rather than Rao--Kupper ties.

\paragraph{MultiPref regimes.} MultiPref \citep{miranda2025hybrid} contains $10{,}461$ response pairs with four human judgments per pair, a literal tie option, and four evaluation axes. Among $2{,}919$ same-generator pairs, tie-rate proxies under a zero-margin assumption are $\hat\nu=2.40$ for overall preference and $2.52$ for helpfulness, but $13.4$ for truthfulness and $52.9$ for harmlessness. Fitting the Rao--Kupper tie parameter with empirical generator-strength margins held fixed gives the same ordering ($1.78$, $1.81$, $10.1$, and $36.9$). These strengths are logits of observed win fractions, counting ties as half wins. Both the proxies and these restricted model fits fall on both sides of the transition. The above-transition acquisition pools, however, contain only $567$ and $338$ pairs near the predicted peaks, fewer than a $2{,}000$-pair batch; truthfulness margins also fail to improve held-out ternary calibration over an outcome-frequency baseline. We therefore use these axes to illustrate fitted tie regimes, not to compare selectors.

\begin{figure}[htbp]
  \centering
  \includegraphics[width=0.9\linewidth]{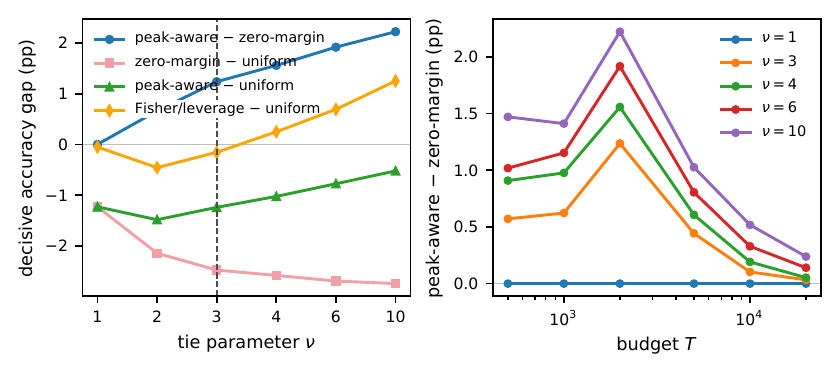}
  \caption{Synthetic Rao--Kupper acquisition. Left: decisive-pair accuracy contrasts at $T=2000$ as the true tie parameter varies. Right: peak-centered minus zero-margin accuracy against budget. Each point averages paired differences over nine dimension--scale configurations and $30$ seeds ($270$ setting--seed pairs); no uncertainty intervals are shown. Both peak-centered and Fisher/leverage acquisition use fitted parameters. The $\nu=2$ curve is omitted only from the right panel.}
  \label{fig:synthetic}
\end{figure}

\paragraph{Synthetic acquisition study.} The controlled Rao--Kupper study spans $\nu\in\{1,2,3,4,6,10\}$, dimensions $d\in\{20,100,500\}$, log-normal pair scales with coefficient of variation $\mathrm{CV}(s)\in\{0,0.5,1\}$, and six budgets from $500$ to $20{,}000$, with $30$ seeds per setting. The positive scale $s$ is observed by the learner, and the generative margin is $\theta_\star^\top z/s$. The active selectors use fitted parameters. The Fisher/leverage rule scores candidate $i$ by $s_i^{-2}\lambda_{\hat\nu}(\hat\theta^\top z_i/s_i)z_i^\top A^{-1}z_i$. Here $A$ is initialized at $0.01I$ and accumulates acquisition-time Fisher contributions from the pilot onward. The rule selects batches of up to $50$ from random candidate sets of at most $5{,}000$ and refits after every $1{,}000$ post-pilot acquisitions. Decisive-pair accuracy measures predicted signs on held-out non-tied outcomes. This selector has the highest mean decisive-pair accuracy in $260$ of $324$ settings; it is a directional design rule, not a true-parameter oracle. \Cref{fig:synthetic} shows the accuracy comparisons. At $T=2000$, peak-centered minus zero-margin gains are $0.66$ and $1.24$ points at $\nu=2$ and $3$: the estimated band center can differ from zero even when the true fixed-parameter information peak is zero. These predictive comparisons therefore complement the scalar information calculation rather than directly measuring its profile.

\paragraph{Chess estimates.} The full-collection zero-margin tie rate gives $\hat\nu=3.03$, while fitting the Rao--Kupper tie parameter with empirical player-strength margins held fixed gives $3.12$ over $154{,}146$ games. A descriptive joint fit on a $59{,}857$-game analysis subset gives $3.16$. The temporally separated experiment keeps players with at least $30$ games among the $200$ most active. The 2008 cutoff yields $20{,}855$ history and $45{,}592$ later games; the 2019 cutoff yields $53{,}781$ and $5{,}971$, so the latter supports only $T=2000$. In the fifteen accuracy comparisons with zero-margin selection across cutoffs, BH adjustment retains the $0.62$-point zero-margin trough at $T=2000$ ($p=9\times10^{-4}$) and the $0.16$-point pre-cutoff-calibrated peak contrast at $T=20{,}000$ ($p=0.004$). The other effects and all log-loss results are omitted.

\paragraph{Nuisance information in chess.} A scalar diagnostic approximates the pre-2008 historical margin distribution by a Gaussian and holds fitted player strengths fixed. Its raw $\kappa\kappa$-curvature proxy per new phase-two comparison is $8.1$, $3.2$, $1.6$ and $0.8$ at budgets $2$k, $5$k, $10$k and $20$k, exceeding $J_{\mathrm{crit}}(\hat\nu_{\rm hist})\approx7.4$ (pre-2008 estimate $\hat\nu_{\rm hist}=3.225$) only at $2$k. This comparison is fragile: $J_{\mathrm{crit}}$ is steep just above $\nu=3$ (\cref{eq:Jcrit} gives $56.1$ at $\nu=3.03$ and $10.4$ at $3.16$), so a small change in $\hat\nu_{\rm hist}$ changes the conclusion. Accounting for uncertainty in the historical reward fit requires a profiled or full joint information calculation. For the history-calibrated selector, history sets the acquisition band; the final fit re-estimates reward and tie parameters from pilot-plus-batch labels. The scalar comparison therefore does not explain the predictive contrasts. The rank-one construction in \cref{eq:rankone-2d} allows an off-center directional advantage, but its cancellation condition has not been verified on those acquired batches. Tie frequency also varies with player strength \citep{glickman2025strengthties}, so constant $\nu$ is only an approximation.

\paragraph{Arena-55k below-transition experiment.} Arena-55k contributes $55{,}567$ usable pairs after excluding $1{,}910$ degenerate or non-finite feature rows (tie fraction $0.306$). Prompt-disjoint groups give a $16{,}639$-pair calibration set, a $27{,}807$-pair acquisition pool, and an $11{,}121$-pair test block. The ridge penalty is selected once per budget and seed on a validation fold within the pilot and fixed across methods; temperature and $\nu$ are fitted by ternary maximum likelihood on five-fold cross-fitted held-out margins. The calibration-set estimate is $\hat\nu=2.04$, and the off-center band is placed at $|\xi|=1.67$, the peak for $\nu=6$ on the calibrated log-odds scale. A uniform pilot of $\min(2000,T/3)$ precedes the selected batch. The experiment uses ten paired seeds, and \cref{tab:main-ties}'s two reported zero-band versus off-center contrasts are adjusted together with Benjamini--Hochberg (paired $t$: $+.68$, $p=.006$ at $T=2$k and $+.31$, $p=.034$ at $10$k). On the test block, the constant calibration-frequency predictor scores $1.098$ nats, while the three fitted methods score $1.051$--$1.059$ at $T=2000$ and $1.031$--$1.033$ at $T=10{,}000$. Pilot-only calibration and penalty selection by decisive-pair accuracy move the reported contrasts by at most $0.3$ points.

\begin{figure}[t]
  \centering
  \includegraphics[width=0.92\linewidth]{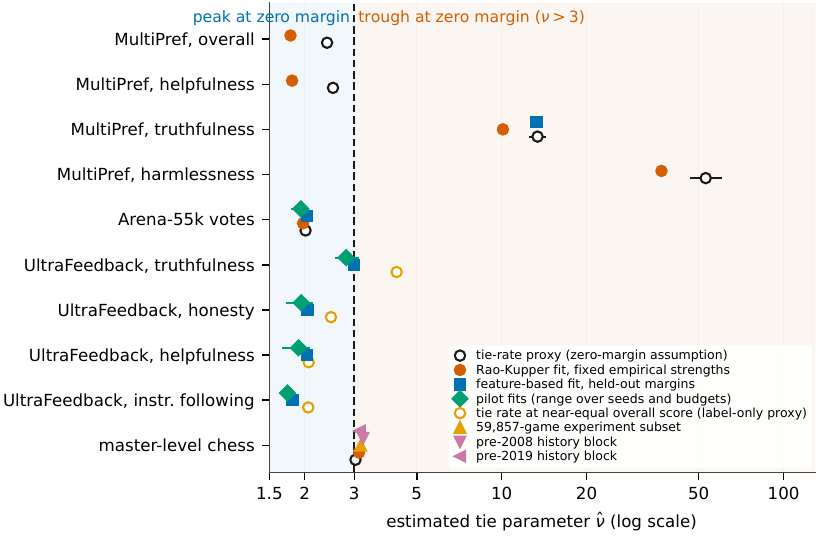}
  \caption{Frozen-representation survey of tie-rich datasets relative to the $\nu = 3$ transition (log scale). Open black circles are tie-rate proxies transformed under a zero-margin assumption, with comparison-clustered bootstrap intervals where available; filled circles fit the Rao--Kupper tie parameter with empirical generator or player strengths held fixed; squares are feature-based fits calibrated on held-out margins; diamonds are pilot fits (range over seeds and budgets); open orange circles are label-only proxies for the UltraFeedback axes. The triangular chess markers are joint strength and tie-parameter fits on the analysis subset and two earlier history blocks. Adapted truthfulness representations and source-specific estimates appear in \cref{app:ties-finetuned,app:ties-source}.}
  \label{fig:survey}
\end{figure}

\paragraph{UltraFeedback Aspect Axes.} The analysis uses within-prompt completion pairs with distinct GPT-4 overall scores, at most five per prompt. Because each pair feature is a difference of two completion embeddings, additional within-prompt pairs can be reconstructed as signed sums; $79{,}564$ are recovered, while $848$ inconsistent reconstructions are discarded. Per aspect, equal ratings define ties and missing ratings are dropped. Near-identical truncated responses below $1\%$ of the median feature norm are also excluded, leaving $320{,}888$--$348{,}572$ pairs per axis. The experiment uses an $8{,}000$-prompt history cap, ten paired seeds, and budgets $2{,}000$ and $10{,}000$. The direction of each contrast is determined from the history estimate: peak minus zero above $3$, and zero minus the fixed $\nu=6$ band otherwise. History estimates are $2.99$ (conditional calibration $95\%$ CI $[2.935,3.047]$) for truthfulness, $2.04$ for honesty, $2.04$ for helpfulness, and $1.81$ for instruction following. The two-budget contrasts are $+0.94/+0.72$ points for truthfulness, $+0.49/+1.02$ for honesty, $+0.70/+0.08$ for helpfulness, and $+0.64/+0.89$ for instruction following; five of eight survive BH adjustment. Every fitted method beats the constant outcome-frequency predictor on ternary log loss in every seed. Pilot-only calibration gives the same signs. \Cref{fig:survey} places the measured tie-rich datasets on the $\nu$ axis; the experiment script is in the code repository.

\input{tie_results}

\Cref{fig:rk-information,fig:tie-landscape,fig:peak-advantage} show the scalar information profiles, the continuous movement of the maximizing margin, and the size of its information advantage. These analytical plots describe the homogeneous scalar model; the empirical comparisons above assess whether that geometry transfers to acquisition.

\subsection{Relation to Silent-Supervision Objectives}
\label{app:silent-relation}
In \citet{lv2026silent}, $\delta_M$ constructs the tied subset while the policy-loss margin is $\delta=\delta_M/2$. Write their symmetric tie loss as $L_{\mathrm{SymTie}}(\xi;\delta)=-\tfrac12[\log\sigma(\xi-\delta)+\log\sigma(-\xi-\delta)]$. For $\delta>0$, $\nu=e^\delta$ and $-\log p_0(\xi;e^\delta)=2L_{\mathrm{SymTie}}(\xi;\delta) -\log(e^{2\delta}-1)$. Their complete objective averages preferred and tied subsets separately, with relative weight $\alpha=1$ on the tied-subset risk in the experiments; it is not generally an ordinary joint Rao--Kupper likelihood. Their setting $\delta_M=3$ therefore neither equals nor calibrates our $\nu=3$ transition.

\section{Reproducibility}
\label{app:repro}
\paragraph{Datasets and Label Provenance.} The source-allocation experiments use SHP, UltraFeedback, HelpSteer3, and HH-RLHF. The tie survey additionally processes WebGPT, PKU-SafeRLHF, Skywork, PPE, RewardBench, Arena-55k, Arena-100k, and MultiPref \citep{nakano2021webgpt,bai2022hh,pku_saferlhf,liu2024skywork,frick2024ppe,lambert2024rewardbench,chiang2024arena,miranda2025hybrid}. SHP preferences are inferred from Reddit votes with a timestamp filter \citep{ethayarajh2022shp,ethayarajh2022vusable}; UltraFeedback uses GPT-4 feedback \citep{cui2023ultrafeedback}; and HelpSteer3 uses three to five human raters per pair \citep{wang2025helpsteer3}. HH-RLHF pairs share their dialogue history and differ in the final assistant response; our input uses the first human turn as the prompt and the final assistant turn as the response \citep{bai2022hh}. The dataset subset defines the source: harmless-base ($42{,}537$ pairs), helpful-base ($43{,}835$), helpful-online ($22{,}007$), or helpful-rejection-sampled ($52{,}421$). The complete collection contains $160{,}800$ pairs over $61{,}568$ normalized prompts.

UltraFeedback and HH-RLHF are MIT licensed; HelpSteer3 is CC-BY-4.0; PKU-SafeRLHF is CC-BY-NC-4.0; RewardBench and MultiPref are ODC-BY; and Arena-55k is Apache-2.0. SHP describes Reddit-derived source terms. PPE-Human-Preference-V1 and Arena-100k license prompts under CC-BY-4.0 and refer model outputs to the providers' terms. The chess data are from \texttt{Q-bert/Elite-Chess-Games} \citep{qbert2024elitechess}, which repackages the Kaggle collection of \citet{lazaro2021gmchess}; $154{,}146$ games remain after cleaning.

\paragraph{Representations.} We extract frozen representations from \texttt{Qwen/Qwen2.5-7B-Instruct} \citep{qwen2025qwen25}, \texttt{mistralai/Mistral-7B-Instruct-v0.3} \citep{jiang2023mistral}, and \texttt{meta-llama/Meta-Llama-3-8B-Instruct} \citep{grattafiori2024llama3} in \texttt{float16}. Each input concatenates the prompt and one response and mean-pools the final hidden state over non-padding tokens. The maximum length is $512$ tokens. Feature dimensions are $3{,}584$ for Qwen and $4{,}096$ for Mistral and Llama. A comparison is $z=\phi(\text{chosen})-\phi(\text{rejected})$; no corpus-level normalization is applied. Qwen2.5-7B-Instruct and Mistral-7B-Instruct-v0.3 are released under Apache-2.0; Meta-Llama-3-8B-Instruct uses the Meta Llama 3 Community License Agreement.

\paragraph{Splits and Exclusions.} In the source-allocation benchmark, acquisition, reference, and test blocks are disjoint by normalized prompt and contain $45\%$, $25\%$, and $20\%$ of prompts; the remaining $10\%$ is unused. Within a block some pairs repeat, chiefly as reversed-order copies ($1{,}574$ on UltraFeedback, $764$ on HH-RLHF, and at most $10$ on SHP and HelpSteer3); they are not treated as independent cross-block evidence. Orientation is randomized by negating half the pair differences and flipping their labels. Pairs whose two responses become identical after truncation are excluded: $5.8\%$--$7.7\%$ on SHP and UltraFeedback, $0.3\%$--$0.4\%$ on HH-RLHF, $0.1\%$ on WebGPT, and $22.1\%/26.1\%/22.1\%$ on HelpSteer3 with Qwen/Mistral/Llama.

\paragraph{Fitting and Model Selection.} Source-allocation experiments fit ridge-logistic Bradley--Terry models with scikit-learn's \texttt{lbfgs} solver and no intercept. The pilot contains $\min\{2000,\lceil0.33T\rceil\}$ labels. A prompt-disjoint validation fold comprising $25\%$ of the pilot selects $C\in\{10^{-6},\ldots,10\}$ by validation accuracy and is not refitted; $C$ is then fixed across paired methods. Reference-fit methods use a prompt-disjoint 75/25 fit/validation split within the independent reference block and never access the test block. The primary source study uses $T=4000$, $20$ paired seeds, and rank-$64$ pilot projections; the allocation criteria, their optimization, and the weights are specified in \cref{app:a1-tables}. Randomization is independent across methods, while paired comparisons use the same test examples.

\paragraph{Statistical Analysis.} The primary source study uses exact two-sided paired sign-flip tests with Benjamini--Hochberg correction (six tests per dataset). Tie-direction tests use paired $t$-tests. The matched-deployment factorial uses $30$ paired seeds, while chess uses ten. 

\paragraph{Target Sources.} Each allocation setting tilts toward two targets. SHP/Qwen uses \texttt{askhr} (mean pool share $2.7\%$) and \texttt{legaladvice} ($5.9\%$); SHP/Mistral uses \texttt{askacademia} ($8.0\%$) and \texttt{askphysics} ($3.2\%$); UltraFeedback uses \texttt{flan\_v2\_cot} (about $4.6\%$) and \texttt{truthful\_qa} ($1.4\%$); and HelpSteer3 uses \texttt{multilingual} (about $17\%$) and \texttt{code} ($20\%$). SHP/Llama and HelpSteer3/Llama use the corresponding Qwen targets. HH-RLHF uses \texttt{harmless-base} ($26.5\%$) and \texttt{helpful-online} (about $13.6\%$). Finite-pool caps are enforced when a requested target quota exceeds the available pairs.

\paragraph{Compute and Reproducibility Materials.} Feature extraction and LoRA training use 48-GB NVIDIA RTX A6000 GPUs; other fitting and analysis use CPUs. Extraction takes a few GPU-hours per dataset--encoder pair, and the $260$ LoRA fits in \cref{tab:lora} used about $90$ GPU-hours for training, excluding setup and evaluation.  The source-allocation runs use Python 3.11, NumPy 1.26.4, SciPy 1.17.1 and scikit-learn 1.9.0; LoRA uses PyTorch 2.6.0 with CUDA 12.4, Transformers 4.49.0 and PEFT 0.20.0. The repository includes the analysis code, experiment scripts, result records, and some instructions for regenerating large intermediate artifacts such as the extracted feature caches.

\paragraph{Tie-Model Likelihood.} The primary empirical tie-parameter estimates, the dataset measurements, the calibration, and the chess acquisition experiments use the Rao--Kupper likelihood in \cref{eq:rk}. For comparison, we report Davidson estimates on the Rao--Kupper zero-margin scale, $\widetilde\nu_D=(1+p_0^D(0))/(1-p_0^D(0))$, where $p_0^D(0)$ is the Davidson tie probability at zero margin: with empirical generator or player strengths held fixed, Davidson and Rao--Kupper give $1.80$ versus $1.78$ for MultiPref overall and $3.35$ versus $3.12$ for full-collection chess. Davidson has a different information profile, with its transition at $\nu_D=4$ ($\widetilde\nu_D=5$ on this scale; \cref{app:three-category}), so it is not used to choose acquisition bands.

\newpage

\end{document}

%% file: proofs_detail.tex
\subsection{Proof of the Fixed-Quota Deployment Decomposition}
\label{app:proof-fixed-quota}

\begin{proof}[Proof of \cref{prop:shifted-main}]
Under \cref{eq:local-source-model}, the estimating equation with fixed counts
$n_k=Tm_k$ is linear, hence
\begin{equation}
\hat\theta_m-\theta_m
=A_m^{-1}\frac1T\sum_{k=1}^K\sum_{i=1}^{n_k}\varepsilon_{ki}.
\end{equation}
It follows that $\E\hat\theta_m=\theta_m$ and
\begin{equation}
\operatorname{Cov}(\hat\theta_m)
=\frac1T A_m^{-1}\left(\sum_km_kV_k\right)A_m^{-1}
=\frac1T A_m^{-1}B_mA_m^{-1}.
\end{equation}
The exact quadratic identity
\begin{equation}
R_q(\theta)-R_q(\theta_q)=\frac12\|\theta-\theta_q\|_{H_q}^2
\end{equation}
and the bias--variance decomposition of this squared norm give
\cref{eq:deployment-risk}.
\end{proof}

\subsection{Proof of the Variance-Optimal Source-IW Result}
\label{app:proof-optimal-source-iw}

\begin{proof}[Proof of \cref{prop:optimal-source-iw}]
At $\theta_q$, the weighted estimating function in
\cref{eq:source-iw-ee} has expectation
$\sum_kq_kH_k(\theta_k-\theta_q)=0$ and Jacobian $-H_q$. Fixed source
counts eliminate variation in the source means, while independence within and
across sources gives
\begin{equation}
\operatorname{Var}\!\left(
\sum_kq_k\frac1{n_k}\sum_{i=1}^{n_k}\varepsilon_{ki}
\right)=\frac1T\sum_k\frac{q_k^2}{m_k}V_k.
\end{equation}
The estimating equation is linear, so multiplication by $H_q^{-1}$ yields
\cref{eq:source-iw-cov}; the estimator is exactly unbiased in the stated local
model. Taking the trace against $H_q/2$ yields
$(2T)^{-1}\sum_kq_k^2a_k/m_k$. Finally,
\begin{equation}
\sum_k\frac{q_k^2a_k}{m_k}
\geq\left(\sum_kq_k\sqrt{a_k}\right)^2
\end{equation}
by Cauchy--Schwarz, with equality exactly when
$m_k\propto q_k\sqrt{a_k}$. For unequal costs, the Lagrangian first-order
condition is $-q_k^2a_k/(2n_k^2)+\eta c_k=0$, which gives the stated count.
\end{proof}

\paragraph{Lower bounds, pool sizes and integer allocations.}
With deterministic bounds $L_k\leq n_k\leq U_k$, the continuous optimum has
the clipped square-root form
\begin{equation}
n_k^\star(\lambda)=\min\!\left\{U_k,
\max\!\left[L_k,q_k\sqrt{\frac{a_k}{\lambda c_k}}\right]\right\},
\label{eq:source-iw-waterfill}
\end{equation}
where $\lambda$ enforces the budget. For equal integer costs, an exact optimum
is obtained by starting at feasible integer lower bounds, positive on the
deployment support, and repeatedly assigning the next available label to the
unsaturated source with largest decrement
$q_k^2a_k/[2n_k(n_k+1)]$. This is exact because the objective is separable and
the decrements decrease with $n_k$.

For a fixed source population of size $M_k>1$ sampled uniformly without replacement, let $V_k^{\mathrm{FP}}$ be its score covariance with denominator $M_k-1$. The conditional source contribution is
$q_k^2(1/n_k-1/M_k)V_k^{\mathrm{FP}}$. The subtraction is constant in $n_k$,
so the interior square-root rule is unchanged and $n_k\leq M_k$ becomes a cap.
This is a design-based diagnostic, not a variance formula for fresh noisy
annotations on a reused comparison.

\subsection{Placement error for general convex risks}
\label{app:global-placement}

\begin{proposition}[Global Placement Identity]
\label{prop:bregman}
Let each $R_k$ be convex and continuously differentiable on an open convex
parameter domain, and suppose $R_u=\sum_ku_kR_k$ is strictly convex with an
interior minimizer $\theta_\star(u)$ for every mixture considered. Then, for
every allocation $m$, deployment mixture $q$, and estimator $\hat\theta_T$
with integrable deployment risk,
\begin{align}
\E R_q(\hat\theta_T)-R_q(\theta_\star(q))
&=D_{R_q}(\theta_\star(m),\theta_\star(q)) \nonumber\\
&\quad+\{\E R_q(\hat\theta_T)-R_q(\theta_\star(m))\}.
\label{eq:bregman-decomposition}
\end{align}
The first term is nonnegative, independent of $T$, and vanishes if and only if
$\theta_\star(m)=\theta_\star(q)$. The term in braces converges to zero for a
consistent estimator whenever its deployment risks are uniformly integrable;
it need not be nonnegative. If the parameter domain is $\R^d$ and $R_q$ is $\mu$-strongly convex and $L$-smooth,
then, with $g=\nabla R_q(\theta_\star(m))$,
\begin{equation}
\frac{\|g\|^2}{2L}\leq
D_{R_q}(\theta_\star(m),\theta_\star(q))
\leq\frac{\|g\|^2}{2\mu}.
\end{equation}
If the $R_k$ are twice continuously differentiable and
$H_m=\nabla^2R_m(\theta_\star(m))$ is nonsingular, then
\begin{align}
g&=\sum_k(q_k-m_k)\nabla R_k(\theta_\star(m)),\\
\left.\frac{\mathrm d}{\mathrm d\epsilon}
\theta_\star(m+\epsilon(q-m))\right|_{\epsilon=0}
&=-H_m^{-1}g.
\end{align}
\end{proposition}

\begin{proof}
The first-order condition gives $\nabla R_q(\theta_\star(q))=0$, so the
definition of the Bregman divergence gives \cref{eq:bregman-decomposition}
after adding and subtracting $R_q(\theta_\star(m))$. Strict convexity gives the
equality condition, and consistency plus uniform integrability gives the
convergence claim. For the lower gradient bound, put $x=\theta_\star(m)$.
On $\R^d$, smoothness gives
$R_q(x-g/L)\le R_q(x)-\|g\|^2/(2L)$, and the deployment minimizer has no
larger risk than $x-g/L$. For the upper bound, strong convexity gives
$R_q(\theta_\star(q))\ge R_q(x)+g^\top(\theta_\star(q)-x)
+\tfrac\mu2\|\theta_\star(q)-x\|^2$; completing the square yields the result.
Finally,
$\nabla R_m(\theta_\star(m))=0$ gives the first identity; differentiating the
first-order condition for $R_{m+\epsilon(q-m)}$ and applying the implicit
function theorem gives the sensitivity formula.
\end{proof}

\subsection[Proof for an arbitrary deployment mixture]{Proof of \cref{prop:shifted}}

\begin{proof}[Proof of \cref{prop:shifted}]
Since $H_\star^k\theta_\star^k = H_\star^k\theta_\star(m) - \mu_k(m)$, for any
count vector $N$ with $\hat m = N/T$ the estimating equation
$\sum_i s_{k_i}(\hat\theta_T) = 0$ is linear in $\theta$ and gives, exactly,
\begin{align}
    \hat\theta_T
    &= \Bigl(\sum_i H_\star^{k_i}\Bigr)^{-1}\Bigl(\sum_i H_\star^{k_i}\theta_\star^{k_i} + \sum_i \varepsilon_i\Bigr)
    = \theta_\star(\hat m) + (TH_{\hat m})^{-1}\sum_i \varepsilon_i,
    \nonumber\\
    \theta_\star(\hat m) - \theta_\star(m) &= -H_{\hat m}^{-1}\sum_k \delta_k\,\mu_k(m),
    \label{eq:pS-exact}
\end{align}
with $\delta := \hat m - m$; the second identity holds because
$\sum_k \hat m_k H_\star^k\theta_\star^k = H_{\hat m}\theta_\star(m) - \sum_k \delta_k\mu_k(m)$
by $\sum_k m_k\mu_k(m) = 0$. Conditionally on the realized source sequence
(equivalently, on its count vector $N$),
$\E[\hat\theta_T \mid N] = \theta_\star(\hat m)$ and
$\operatorname{Cov}(\hat\theta_T \mid N)
= (TH_{\hat m})^{-1}\bigl(\sum_i H_\star^{k_i}\bigr)(TH_{\hat m})^{-1} = T^{-1}H_{\hat m}^{-1}$.
Since $R_q$ is an exact quadratic, expanding it at $\theta_\star(m)$ and taking
expectations,
\begin{align}
    \E R_q(\hat\theta_T) - R_q(\theta_\star(q))
    &= \tfrac12\|\theta_\star(m) - \theta_\star(q)\|^2_{H_q}
    + \bigl(\theta_\star(m) - \theta_\star(q)\bigr)^\top H_q\,\E[\theta_\star(\hat m) - \theta_\star(m)]
    \nonumber\\
    &\quad + \tfrac12\E\|\theta_\star(\hat m) - \theta_\star(m)\|^2_{H_q}
    + \tfrac{1}{2T}\E\operatorname{tr}\bigl(H_q H_{\hat m}^{-1}\bigr),
    \label{eq:pS-expand}
\end{align}
the terms linear in the noise vanishing because $\E[\varepsilon_i \mid N] = 0$.
This identity is exact for every $T$ and uses only the first two moments of
$\varepsilon$.

\emph{Case (i).} With deterministic counts, replace $m$ by $\hat m$ throughout:
$\delta = 0$, the second and third terms of \cref{eq:pS-expand} vanish, and
the last equals $(2T)^{-1}\operatorname{tr}(H_q H_{\hat m}^{-1})$, which is
\cref{eq:shifted}; $\E\hat\theta_T = \theta_\star(\hat m)$ and
$\operatorname{Cov}(\hat\theta_T) = T^{-1}H_{\hat m}^{-1}$ follow from
\cref{eq:pS-exact}.

\emph{Case (ii).} Now $T\hat m \sim \operatorname{Multinomial}(T, m)$, so
$\E\delta = 0$, $\E[\delta\delta^\top] = T^{-1}(\operatorname{diag} m - mm^\top)$
and $\E\|\delta\|^p = O(T^{-p/2})$. Write $D := \sum_k \delta_k H_\star^k$ and
$u := \sum_k \delta_k\mu_k$. Two applications of the resolvent identity
$(A + D)^{-1} = A^{-1} - A^{-1}D(A+D)^{-1}$ turn \cref{eq:pS-exact} into
\begin{equation}
    \theta_\star(\hat m) - \theta_\star(m)
    = -H_m^{-1}u + H_m^{-1}DH_m^{-1}u - H_m^{-1}DH_m^{-1}DH_{\hat m}^{-1}u,
    \label{eq:pS-resolvent}
\end{equation}
and because every $H_\star^k$ is positive definite,
$\|H_{\hat m}^{-1}\| \le [\min_k \lambda_{\min}(H_\star^k)]^{-1}$ uniformly
over the simplex, so the third term is bounded by a constant times
$\|\delta\|^3$ and has expectation $O(T^{-3/2})$. Taking expectations,
$\E u = 0$ and
\begin{align*}
    \E\bigl[H_m^{-1}DH_m^{-1}u\bigr]
    &= H_m^{-1}\sum_{k,l}\E[\delta_k\delta_l]\,H_\star^kH_m^{-1}\mu_l\\
    &= T^{-1}H_m^{-1}\Bigl[\sum_k m_kH_\star^kH_m^{-1}\mu_k - H_mH_m^{-1}\sum_l m_l\mu_l\Bigr]
    = \beta_m/T,
\end{align*}
so $\E[\hat\theta_T - \theta_\star(m)] = \E[\theta_\star(\hat m) - \theta_\star(m)] = \beta_m/T + O(T^{-3/2})$.
For the second moment, the first term of \cref{eq:pS-resolvent} gives
$\E[u^\top H_m^{-1}H_qH_m^{-1}u] = T^{-1}\operatorname{tr}\bigl(H_qH_m^{-1}(\sum_k m_k\mu_k\mu_k^\top)H_m^{-1}\bigr)$,
since $\E[uu^\top] = T^{-1}\sum_k m_k\mu_k\mu_k^\top$ by $\sum_k m_k\mu_k = 0$,
and the remaining contributions are $O(T^{-3/2})$; likewise
$\E\operatorname{tr}(H_qH_{\hat m}^{-1}) = \operatorname{tr}(H_qH_m^{-1}) + O(1/T)$
because $\E D = 0$. Inserting the mean and the second moment into
\cref{eq:pS-expand} and using
$H_m^{-1}\bigl(\sum_k m_kH_\star^k\bigr)H_m^{-1} = H_m^{-1}$ to combine the
within-source term $\operatorname{tr}(H_qH_m^{-1})$ with the between-source
term into the sandwich $\operatorname{tr}(H_qH_m^{-1}\Omega_mH_m^{-1})$ gives
(ii). The direct moment bounds control the expectation of each remainder,
so no additional uniform-integrability hypothesis is needed.
For $T = 1$ the estimator is $\theta_\star^k + (H_\star^k)^{-1}\varepsilon$
with probability $m_k$, so $\E\hat\theta_1 = \sum_k m_k\theta_\star^k \ne \theta_\star(m)$
in general, which shows that the bias is not an artifact of the expansion.
For non-affine scores, the corresponding bias contribution and the
conditions needed to control it are discussed in \cref{rem:shifted-scope}.
\end{proof}

\subsection[Proof of the Rao--Kupper Fisher profile]{Proof of \cref{lem:rk}}

\begin{proof}
Set $t=e^\xi>0$. The probabilities in \cref{eq:rk} become
\begin{equation}
    p_+(t) = \frac{t}{\nu+t}, \qquad
    p_-(t) = \frac{1}{1+\nu t}, \qquad
    p_0(t) = \frac{(\nu^2-1)\,t}{(\nu+t)(1+\nu t)}.
    \label{eq:pA-probs}
\end{equation}
Their sum is one over the common denominator $(\nu+t)(1+\nu t)$.
Using $\partial_\xi=t\partial_t$ and
$\log p_+(\xi)=\xi-\log(\nu+e^\xi)$, we obtain
\begin{equation}
    \partial_\xi \log p_+
    = 1 - \frac{e^{\xi}}{\nu+e^{\xi}}
    = \frac{\nu}{\nu+e^{\xi}}
    \;\overset{t=e^{\xi}}{=}\; \frac{\nu}{\nu+t}.
    \label{eq:pA-splus}
\end{equation}
Since $\log p_-(\xi) = -\log(1+\nu e^{\xi})$,
\begin{equation}
    \partial_\xi \log p_-
    = -\frac{\nu e^{\xi}}{1+\nu e^{\xi}}
    \;\overset{t=e^{\xi}}{=}\; -\frac{\nu t}{1+\nu t}.
    \label{eq:pA-sminus}
\end{equation}
For $\nu>1$, differentiating
$\log p_0(\xi)=\log(\nu^2-1)+\xi-\log(\nu+e^\xi)-\log(1+\nu e^\xi)$ gives
\begin{equation}
    \partial_\xi \log p_0
    = \frac{\nu}{\nu+t} - \frac{\nu t}{1+\nu t}
    = \frac{\nu(1+\nu t) - \nu t(\nu+t)}{(\nu+t)(1+\nu t)}
    = \frac{\nu(1-t^2)}{(\nu+t)(1+\nu t)},
    \label{eq:pA-szero}
\end{equation}
At $\nu=1$ the tie category has zero probability and its log score is
undefined. We assign its Fisher contribution the value
$p_0(\partial_\xi\log p_0)^2=0$, consistent with the limit
$\nu\downarrow1$: the probability tends to zero while the score remains
bounded. Thus, for every $\nu\ge1$, substituting the scores into
$\lambda_\nu(\xi)=\sum_y p_y(\partial_\xi\log p_y)^2$ and combining terms gives
\begin{equation}
    \lambda_\nu(\xi)
    = \frac{\nu^2\,t\,(\nu t^2+2t+\nu)}{(\nu+t)^2(1+\nu t)^2}.
    \label{eq:pA-lambda}
\end{equation}
This is \cref{eq:lambda} after substituting $t=e^\xi$. At $t=1$ it gives
$\lambda_\nu(0)=2\nu^2/(\nu+1)^3$.
Moreover, $t\mapsto1/t$ exchanges $p_+$ and $p_-$ and leaves $p_0$
unchanged. The squared scores have the same symmetry, hence
$\lambda_\nu(-\xi)=\lambda_\nu(\xi)$.

Differentiating \cref{eq:pA-lambda} and factoring the numerator yields
\begin{equation}
    \frac{d\lambda}{dt}
    = -\,\frac{\nu^3\,(t-1)(t+1)\,\bigl[\nu t^2 + (3-\nu^2)t + \nu\bigr]}
              {(\nu+t)^3 (1+\nu t)^3}.
    \label{eq:pA-deriv}
\end{equation}

The denominator and $\nu^3(t+1)$ are positive for $t>0$. Away from $t=1$,
the derivative therefore has the opposite sign to
\begin{equation}
    s(t) := (t-1)\,Q(t), \qquad Q(t) := \nu t^2 + (3-\nu^2)t + \nu.
    \label{eq:pA-aux}
\end{equation}
Dividing $Q$ by the positive leading coefficient $\nu$, its roots solve
\begin{equation}
    t^2 - \Bigl(\nu - \frac{3}{\nu}\Bigr)t + 1 = 0.
    \label{eq:pA-quad}
\end{equation}

The discriminant of \cref{eq:pA-quad} is
\begin{equation}
    \Delta(\nu) = \Bigl(\nu - \frac{3}{\nu}\Bigr)^2 - 4
               = \nu^2 - 10 + \frac{9}{\nu^2}.
    \label{eq:pA-disc}
\end{equation}
Since $\nu-3/\nu$ increases from $-2$ at $\nu=1$ to $2$ at $\nu=3$,
$\Delta(\nu)<0$ for $1<\nu<3$ and $\Delta(\nu)>0$ for $\nu>3$.
At the endpoints, $\nu=1$ gives the double root $t=-1$, outside the
domain, whereas $\nu=3$ gives the double root $t=1$.
For $\nu\ge3$, the roots are positive and reciprocal:
\begin{equation}
    t_\nu^{\pm} = \frac{(\nu - 3/\nu) \pm \sqrt{(\nu-3/\nu)^2 - 4}}{2},
    \qquad t_\nu^{+} t_\nu^{-} = 1.
    \label{eq:pA-roots}
\end{equation}

For $1\le\nu<3$, $Q(t)>0$ on $t>0$; this follows from the negative
discriminant when $\nu>1$ and from $Q(t)=(t+1)^2$ when $\nu=1$.
Thus \cref{eq:pA-deriv} is positive on $(0,1)$ and negative on $(1,\infty)$,
giving a unique maximum at $\xi=0$. At $\nu=3$, $Q(t)=\nu(t-1)^2$,
so the derivative has a triple zero at $t=1$ but the same sign change.
Zero margin remains the unique, degenerate maximum.

For $\nu>3$, the roots satisfy $0<t_\nu^-<1<t_\nu^+$.
The derivative has signs $+,-,+,-$ on the four intervals separated by
$t_\nu^-$, $1$, and $t_\nu^+$. Hence $t=1$ is a local minimum and
$t_\nu^\pm$ are local maxima. Since the information tends to zero at both
ends of $(0,\infty)$, these maxima are global; evenness gives equal values.
Returning to $\xi$, they occur at $\pm\log t_\nu^+$, as stated in
\cref{lem:rk}.
\end{proof}

\paragraph{Relation to other three-category models.}\label{app:three-category}
The transition is not specific to the Rao--Kupper form, but its location is.
For Davidson's tie model,
$p_\pm=e^{\pm\xi/2}/(e^{\xi/2}+e^{-\xi/2}+\nu_D)$ and
$p_0=\nu_D/(e^{\xi/2}+e^{-\xi/2}+\nu_D)$, the same differentiation of its scalar
information $\lambda_D(\xi)$ gives $\lambda_D''(0)=(\nu_D-4)/[8(\nu_D+2)^2]$.
Zero margin therefore turns from a peak into a trough at $\nu_D=4$, where the
zero-margin tie probability is $2/3$ rather than $1/2$. Davidson's model is a
three-category Partial Credit Model with step spacing $\delta_2-\delta_1=2\log\nu_D$,
and this threshold matches the condition $\delta_2-\delta_1>4\log2$ of
\citet{akkermans1997trinary}. The Rao--Kupper model is instead a three-category
Graded Response Model \citep{samejima1969graded} with thresholds $\pm\log\nu$;
in that parametrization, \cref{lem:rk} states that the item information is
bimodal exactly when the threshold spacing $2\log\nu$ exceeds $\log 9$. Moreover,
for $\nu>3$ the maximizers are precisely the margins at which a tie has
probability $1/2$: since $t_\nu+t_\nu^{-1}=\nu-3/\nu$ by \cref{eq:rk-peak},
substituting $e^{\pm\xi_\nu^\star}=t_\nu^{\pm 1}$ into \cref{eq:rk} gives
$p_0(\pm\xi_\nu^\star)=1/2$.

\subsection{The Tie Parameter as a Nuisance: Joint Fisher Information}
\label{sec:nuisance}

The transition in \cref{lem:rk} treats $\nu$ as fixed, whether known or
estimated separately and then held fixed. Estimating it from the same
comparisons changes the information available for $\xi$. Put
$\kappa=\log\nu$ and $t=e^\xi$. We work with $\nu>1$: at $\nu=1$ the tie
category is empty, the threshold is on the boundary, and the usual joint
regularity conditions fail. For an interior parameter, one comparison has
joint Fisher matrix
$\mathcal{I}(\xi,\kappa) = \bigl(\begin{smallmatrix}
\lambda_\nu(\xi) & \gamma_\nu(\xi) \\ \gamma_\nu(\xi) & \tau_\nu(\xi)
\end{smallmatrix}\bigr)$
with, writing $D = (\nu+t)(1+\nu t)$,
\begin{equation}
    \gamma_\nu(\xi) = -\frac{\nu^3 t (t^2-1)}{D^2},
    \qquad
    \tau_\nu(\xi) = \frac{\nu^2 t \bigl[\nu(\nu^2+3)(t^2+1) + 2(3\nu^2+1)t\bigr]}
                         {(\nu^2-1)\,D^2}.
    \label{eq:joint-fisher}
\end{equation}
Both are obtained from the same score computation as \cref{lem:rk}, using
$\partial_\kappa = \nu \partial_\nu$. Explicitly,
\begin{equation}
    \partial_\kappa \log p_+ = -\frac{\nu}{\nu+t},
    \qquad
    \partial_\kappa \log p_- = -\frac{\nu t}{1+\nu t},
    \qquad
    \partial_\kappa \log p_0 = \frac{2\nu^2}{\nu^2-1} - \frac{\nu}{\nu+t}
                               - \frac{\nu t}{1+\nu t},
    \label{eq:kappa-scores}
\end{equation}
and \cref{eq:joint-fisher} follows by forming
$\sum_y p_y (\partial_\xi \log p_y)(\partial_\kappa \log p_y)$ and
$\sum_y p_y (\partial_\kappa \log p_y)^2$ over the common denominator
$D^2$, as in the calculation of \cref{eq:pA-lambda}.
The cross-information is odd in $\xi$
and vanishes at zero margin, $\gamma_\nu(0) = 0$, while
$\tau_\nu(0) = 2\nu^2/[(\nu-1)(\nu+1)^2]$: at an exactly tied latent margin,
learning the preference direction and learning the tie threshold are locally
orthogonal.

\paragraph{Unknown tie parameter.}
If $\nu$ must be identified from the same comparison, the relevant quantity is
the efficient (Schur-complement) information
$I_{\xi \mid \kappa} = \lambda_\nu - \gamma_\nu^2/\tau_\nu$, which simplifies
to
\begin{equation}
    I_{\xi \mid \kappa}(\xi)
    = \frac{4\nu^2}{\nu(\nu^2+3)\bigl(e^{\xi} + e^{-\xi}\bigr) + 2(3\nu^2+1)}.
    \label{eq:schur}
\end{equation}
Its denominator is strictly increasing in
$u:=e^\xi+e^{-\xi}=2\cosh\xi\ge2$. Thus \cref{eq:schur} has a unique
maximum at $\xi=0$ for every $\nu>1$. The fixed-threshold transition does
not survive in this scalar efficient-information profile. Prior information
about the threshold can restore off-center maxima, as the next calculation
shows.

\begin{figure}[htbp]
\centering
\includegraphics[width=\linewidth]{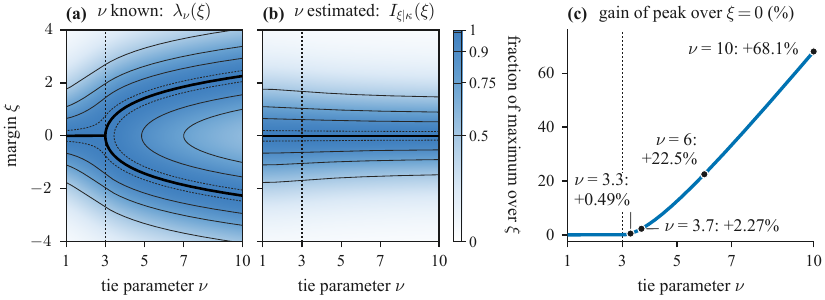}
\caption{Scalar Rao--Kupper information over tie parameter and margin, with each $\nu$ scaled by its own maximum over $\xi$. Thin lines are the levels $0.5$, $0.75$, $0.9$ (solid) and $0.99$ (dashed), thick lines the maximizers, and the dotted line marks $\nu=3$.
\textbf{(a)} For known $\nu$, the ridge of $\lambda_\nu(\xi)$ forks at $\nu=3$ into $\pm\xi_\nu^\star$ (\cref{eq:rk-peak}); the wide $0.99$ band shows how flat the profile is near the transition.
\textbf{(b)} When $\nu$ is estimated from the same comparisons, the efficient information $I_{\xi\mid\kappa}(\xi)$ (\cref{eq:schur}) keeps its ridge at zero for every $\nu>1$.
\textbf{(c)} The known-$\nu$ gain of the peak over zero margin (\cref{eq:peak-curvature-ratio}) is correspondingly small just above $\nu=3$. These are exact calculations for the homogeneous scalar model with feature geometry fixed, not accuracy gains or bounds on multidimensional acquisition performance.}
\label{fig:tie-landscape}
\end{figure}

\Cref{fig:tie-landscape} compares the two profiles over the tie parameter and the margin. With $\nu$ known, the ridge of maximal information forks at $\nu=3$; with $\nu$ estimated from the same comparisons, it stays at zero margin.

\paragraph{Prior information about the tie parameter.}
Let $J\ge0$ be independent previously acquired Fisher information about $\kappa$,
measured per new comparison. Adding it to the threshold block gives
\begin{equation}
    \lambda_{\nu,J} = \lambda_\nu - \frac{\gamma_\nu^2}{\tau_\nu + J},
    \label{eq:lamJ}
\end{equation}
the Schur complement of
$\bigl(\begin{smallmatrix} \lambda_\nu & \gamma_\nu \\
\gamma_\nu & \tau_\nu + J\end{smallmatrix}\bigr)$, which recovers
\cref{eq:schur} at $J = 0$ and $\lambda_\nu$ as $J \to \infty$. It is the exact
efficient information when the previously acquired information is confined
to the $\kappa$ block. For example, comparisons with feature difference
$z=0$ contribute $\tau_\nu(0)$ to $J$ and no information about $\theta$.
A zero latent margin alone does not ensure this: a nonzero $z$ still
contributes $\lambda_\nu(0)zz^\top$ to the reward-parameter block.
With general prior information, the full $(d+1)\times(d+1)$ joint matrix
must be used; \cref{eq:lamJ} alone does not give its Schur complement.

To locate the global maxima of \cref{eq:lamJ}, again use $u=2\cosh\xi$.
With $A := \nu u + 1 + \nu^2$ and
$B := \nu(\nu^2+3)u + 2(3\nu^2+1)$, the two diagonal entries and the square of
the cross-entry are functions of $u$ alone,
\begin{equation}
    \lambda_\nu = \frac{\nu^2(\nu u + 2)}{A^2},
    \qquad
    \gamma_\nu^2 = \frac{\nu^6(u^2-4)}{A^4},
    \qquad
    \tau_\nu = \frac{\nu^2 B}{(\nu^2-1)A^2},
    \label{eq:joint-in-u}
\end{equation}
hence so is $\lambda_{\nu,J}$, and critical points in $\xi > 0$ correspond one
to one with critical points in $u > 2$. Differentiating and putting
$s := u - 2 \ge 0$,
\begin{equation}
    \frac{d\lambda_{\nu,J}}{du}
    = \frac{P(s)}{\bigl[(\nu^2-1)J A^2 + \nu^2 B\bigr]^2},
    \label{eq:lamJ-deriv}
\end{equation}
with, writing $K := J(\nu-1)(\nu+1)^2 + 2\nu^2 > 0$,
\begin{equation}
    P(s) = \nu^3 K\Bigl[J(\nu-3)(\nu-1)(\nu+1)^3 - 2\nu^2(\nu^2+3)\Bigr]
         - 4J\nu^4(\nu^2-1)K\,s
         - J^2\nu^5(\nu^2-1)^2 s^2 .
    \label{eq:Ppoly}
\end{equation}
For $\nu > 1$ and $J \ge 0$ the coefficients of $s$ and $s^2$ are non-positive,
so $P$ is non-increasing on $s \ge 0$ and changes sign at most once, from
positive to negative. Two cases follow. If $P(0) \le 0$, that is
$J(\nu-3)(\nu-1)(\nu+1)^3 \le 2\nu^2(\nu^2+3)$, then $\lambda_{\nu,J}$ is
strictly decreasing in $u$ on $u > 2$ and $\xi = 0$ is its unique global
maximum. If $P(0) > 0$, then $J > 0$, the coefficient of $s^2$ is strictly
negative, and $\lambda_{\nu,J}$ increases and then decreases in $u$, so
$\xi = 0$ is a local minimum and there are exactly two global maxima, at
$\pm\xi^\star(J)$. Since $(\nu-3)(\nu-1)(\nu+1)^3 \le 0$ for $1 < \nu \le 3$,
the first case covers every $J \ge 0$ when $\nu \le 3$; for $\nu > 3$ the two
cases separate exactly at
\begin{equation}
    J_{\mathrm{crit}}(\nu)
    = \frac{2\nu^2(\nu^2+3)}{(\nu-3)(\nu-1)(\nu+1)^3},
    \qquad \nu > 3.
    \label{eq:Jcrit}
\end{equation}
At $J = 0$, \cref{eq:Ppoly} reduces to the constant $-4\nu^7(\nu^2+3) < 0$,
which is the uniqueness statement made after \cref{eq:schur}. As $J \to \infty$,
$\lambda_{\nu,J} \to \lambda_\nu$ uniformly in $\xi$, since $\gamma_\nu^2$ is
bounded and $\tau_\nu \ge 0$, so the correction is at most
$(\sup_\xi \gamma_\nu^2)/J$; the maximizer of $\lambda_\nu$ is non-degenerate
for $\nu > 3$, so $\xi^\star(J) \to \log t_\nu$, the peak of \cref{lem:rk}.
The local curvature computation is a corollary: differentiating twice at zero
margin gives
$\lambda_{\nu,J}''(0) = \lambda_\nu''(0) - 2[\gamma_\nu'(0)]^2/(\tau_\nu(0)+J)$
with $\lambda_\nu''(0) = 2\nu^3(\nu-3)/(\nu+1)^5$ and
$\gamma_\nu'(0) = -2\nu^3/(\nu+1)^4$, which changes sign at the same
\cref{eq:Jcrit}.

\paragraph{Scaling prior information for a batch.}
Consider $n$ homogeneous scalar comparisons with conditionally independent labels given their fixed query features, a shared tie parameter, and independent previously acquired information $J_{\mathrm{tot}}$ confined to the threshold block.
The joint Fisher matrix of the batch
is $\bigl(\begin{smallmatrix} n\lambda_\nu & n\gamma_\nu \\
n\gamma_\nu & n\tau_\nu + J_{\mathrm{tot}}\end{smallmatrix}\bigr)$, whose Schur
complement is
\begin{equation}
    n\Bigl[\lambda_\nu - \frac{\gamma_\nu^2}{\tau_\nu + J_{\mathrm{tot}}/n}\Bigr]
    = n\,\lambda_{\nu,\,J_{\mathrm{tot}}/n}.
    \label{eq:batch-schur}
\end{equation}
Thus the homogeneous scalar criterion uses $J=J_{\mathrm{tot}}/n$:
an off-center maximum requires
$J_{\mathrm{tot}}>nJ_{\mathrm{crit}}(\nu)$.

For a multidimensional batch with conditionally independent labels given fixed query features, sum its joint-information blocks before taking the Schur complement. In a
$d$-dimensional design, the nuisance correction
to the Fisher matrix for $\theta$ is
$I_{\theta\kappa} I_{\kappa\kappa}^{-1} I_{\kappa\theta}$, an outer product of
a single vector and therefore of rank at most one: it removes information from
one direction of $\theta$ only, the direction of
$I_{\theta\kappa} = \sum_i \gamma_\nu(\xi_i)\, z_i$. That direction need not be
$\theta_\star$, but the two-query construction below shows that it can be, in
which case perpendicular information is unchanged.

\paragraph{The rank-one correction in $d > 1$.}
Take $d = 2$, $\theta_\star = e_1$, and the query pair $z_\pm = (\pm a, b)$ with
$a, b > 0$, so the margins are $\pm a$. Each query contributes
$\lambda_\nu(\pm a)\, z_\pm z_\pm^{\top}$, $\gamma_\nu(\pm a)\, z_\pm$ and
$\tau_\nu(\pm a)$ to the three blocks of the joint Fisher matrix. Since
$\lambda_\nu$ and $\tau_\nu$ are even and $\gamma_\nu$ is odd in $\xi$
(\cref{eq:joint-fisher}),
\[
    I_{\theta\theta} = 2\lambda_\nu(a)\begin{pmatrix} a^2 & 0 \\ 0 & b^2 \end{pmatrix},
    \qquad
    I_{\theta\kappa} = \begin{pmatrix} 2a\,\gamma_\nu(a) \\ 0 \end{pmatrix},
    \qquad
    I_{\kappa\kappa} = 2\tau_\nu(a),
\]
and the efficient information for $\theta$ is
\begin{equation}
    I_{\theta\theta} - \frac{I_{\theta\kappa} I_{\theta\kappa}^{\top}}{I_{\kappa\kappa}}
    = \operatorname{diag}\bigl(2a^2\, I_{\xi \mid \kappa}(a),\; 2\lambda_\nu(a)\, b^2\bigr),
    \label{eq:rankone-2d}
\end{equation}
with $I_{\xi\mid\kappa}$ from \cref{eq:schur}. Estimating $\kappa$ reduces
information only in the $e_1$ direction; the $e_2$ entry follows
\cref{lem:rk}. Holding the perpendicular component $b$ fixed and moving the
margin from $a = 0$ to $a = \xi_\nu^\star$ therefore multiplies the
perpendicular information by
$\lambda_\nu(\xi_\nu^\star)/\lambda_\nu(0) = (\nu+1)^2/[8(\nu-1)] = 1 + (\nu-3)^2/[8(\nu-1)]$,
since $\lambda_\nu(\xi_\nu^\star) = \nu^2/[4(\nu^2-1)]$; this exceeds one for
every $\nu > 3$ ($+4.2\%$, $+22.5\%$ and $+68.1\%$ at $\nu = 4, 6, 10$) with no
prior information about $\nu$. Three qualifications make this an existence
result rather than a batch-design theorem. The comparison holds $b$ fixed, so
the query norm grows with $a$; at a fixed norm $a^2 + b^2$ the zero-margin pair
keeps more perpendicular information unless
$b^2 > 8(\nu-1)\,\xi_\nu^{\star 2}/(\nu-3)^2$, that is $b > 5.2$, $3.5$ and
$2.7$ at $\nu = 4, 6, 10$. What matters is that the perpendicular
components cancel in $I_{\theta\kappa}$, which the one-sided pair $(a, \pm b)$
achieves as well as the sign-symmetric pair: for two
copies of $(a, b)$ the vector $I_{\theta\kappa}$ acquires a perpendicular
component, and the efficient $e_2$ information at $a = \xi_\nu^\star$ falls to
$I_{\xi \mid \kappa}(\xi_\nu^\star)\, b^2$ per query, below the zero-margin
value $\lambda_\nu(0)\, b^2$ ($0.096$ against $0.210$ at $\nu = 6$, $b = 1$).
And for a general batch the removed direction is that of
$\sum_i \gamma_\nu(\xi_i) z_i$, which lies along $\theta_\star$ exactly when
$v_\perp := \sum_i \gamma_\nu(\xi_i)\,(z_i)_\perp$ vanishes, with $(z_i)_\perp$
the component of $z_i$ orthogonal to $\theta_\star$; otherwise the
perpendicular block loses the rank-one matrix
$v_\perp v_\perp^{\top}/\sum_i \tau_\nu(\xi_i)$. Whether
the chess features realize this cancellation is discussed in \cref{app:ties}.

For a shared tie parameter, the Schur complement of the summed joint information cannot generally be replaced by an average of per-comparison Schur complements. The scalar prior-information threshold does not prescribe a heterogeneous multidimensional batch.

\subsection{Proofs for Joint Source--Comparison Design}
\label{app:proof-joint-design}

\begin{proof}[Proof of \cref{prop:joint-target}]
Multiplying \cref{eq:joint-pseudotarget} by $H_{m,G}$ shows that
$\theta_{m,G}=\theta_{q,P}$ exactly when
$\sum_km_kH_k(G_k)(\theta_{q,P}-\theta_k)=0$. If
$H_k(G_k)=c_kH_k(P_k)$ and $m_k\propto q_k/c_k$, substitution reduces the
left side to a positive common scalar times the deployment first-order
condition. For necessity, restrict the allocation to $\{k:q_k>0\}$ and
normalize the coefficients $m_kc_k$ to sum to one
and compare them with $q_k$. Affine independence of
$H_k(P_k)(\theta_{q,P}-\theta_k)$ on the positive-$q$ support then forces the
two normalized coefficient vectors to agree, hence $m_k\propto q_k/c_k$.
\end{proof}

Affine independence of these vectors requires at most $d+1$ sources with $q_k>0$. When it fails, the rule $m_k\propto q_k/c_k$ remains sufficient but is no longer necessary: a small multiple of any coefficient vector $\gamma$ with $\sum_k\gamma_k=0$ and $\sum_k\gamma_kH_k(P_k)(\theta_{q,P}-\theta_k)=0$ can be added to the normalized coefficients without changing the target.

\paragraph{The weighted joint proposal.} At the deployment target, let $\psi(Y;k,z)$ be the full fitted-parameter score, $A_q=\E_f[\nabla\psi]$ its sensitivity, $W_q=\nabla^2R_q$ the evaluation curvature, and $K_q=A_q^{-\top}W_qA_q^{-1}$. With the conditional expectation taken under the deployment outcome law, set
\begin{equation}
a(k,z)=\operatorname{tr}\!\left(
\E[\psi\psi^\top\mid k,z]K_q\right).
\label{eq:joint-local-value}
\end{equation}
Assume $A_q$ is nonsingular, $a>0$ $f$-almost everywhere, and $0<\int f\sqrt a<\infty$. Under misspecification, $a(k,z)$ must use the full conditional score second moment. Change of measure gives
$\E_h[(f/h)\ell]=\E_f[\ell]$, so the target is preserved. Its leading scalar
variance criterion is $\int f^2a/h$. Cauchy--Schwarz gives
\begin{equation}
\int\frac{f^2a}{h}\int h
\geq\left(\int f\sqrt a\right)^2,
\end{equation}
with equality precisely at \cref{eq:joint-optimal-proposal}. Marginalizing
that proposal gives the stated source and within-source factors. To retain overlap and bounded weights, mix this design with the deployment law, $h_\epsilon=(1-\epsilon)h^\star+\epsilon f$ for $0<\epsilon\leq1$, which guarantees $w\leq1/\epsilon$. This proposal samples the source at random rather than fixing its count.

\paragraph{Fixed-stratum specialization.}
\label{app:joint-fixed-strata}
The iid result above includes randomness in source membership. With $A_q$, $W_q$ and $K_q$ as above, write $K=K_q$. If the design instead
fixes every phase--source count, write
$\mu_k=\E_{p_k,Y}\psi$, and
$a_k(z)=\E_Y[\psi^\top K\psi\mid k,z]$.  For an importance-weighted
within-source proposal $s_k$, its scalar covariance contribution is
\begin{equation}
 v_k(s_k)=
 \E_{s_k,Y}\!\left[
  \left\{\frac{p_k(Z)}{s_k(Z)}\right\}^{\!2}
  \psi^\top K\psi\right]-\mu_k^\top K\mu_k.
 \label{eq:fixed-stratum-source-value}
\end{equation}
The second term is independent of $s_k$, so Cauchy--Schwarz still gives
$s_k^\star\propto p_k\sqrt{a_k}$.  Once this proposal is fixed, however, the
fixed-quota source objective is $\sum_kq_k^2v_k(s_k)/m_k$, whose interior
minimizer is $m_k\propto q_k\sqrt{v_k(s_k)}$.  More generally, deterministic
  pilot and batch counts require the score-covariance term
$\sum_{h,k}\rho_{hk}\operatorname{Cov}(g_{hk}\mid h,k)$, centered separately
within each phase--source stratum. Here $\rho_{hk}$ is the fraction of observations in phase $h$ and source $k$, and $g_{hk}$ is the per-observation estimating score including its fitting weight. Collapsing strata adds between-stratum mean
    differences that are not sampling variance under this fixed-stratum design.

\paragraph{Quotas chosen from pilot outcomes.}
When pilot outcomes choose the batch quotas and enter the final fit,
conditioning on the quotas does not restore unbiasedness.
\Cref{prop:adaptive-affine} retains the realized pilot contribution in the
affine-score model and gives the fresh-only IW conditions for conditional
unbiasedness. A cross-fitted asymptotic expansion would still require
separate remainder control and would not establish exact
finite-sample unbiasedness.

%% file: sections/allocation_details.tex
\subsection{Finite-Sample Source-Allocation Specification}
\label{app:a1-tables}

Let $D_k^{\rm test}$ contain the test rows from source $k$. For row-level endpoint $M_i$, every reported deployment aggregate is
\begin{equation}
 \widehat M_q=\sum_{k:q_k>0}q_k|D_k^{\rm test}|^{-1}
 \sum_{i\in D_k^{\rm test}}M_i.
 \label{eq:empirical-deployment-metric}
\end{equation}

\begin{table}[t]
  \centering
  \caption{Source-allocation methods. The distinction between phase-two
  deployment sampling and final-count matching matters because every fit also
  contains a pool-proportional pilot.}
  \label{tab:arm-map}
  \small
  \setlength{\tabcolsep}{4pt}
  \begin{tabular}{@{}p{0.29\linewidth}p{0.63\linewidth}@{}}
    \toprule
    Method & Design and role \\
    \midrule
    Deployment-proportional & Draw the acquired phase from $q$ and fit
      unweighted; final counts also include the pilot. \\
    Final-count matching & Choose the closest feasible pilot-plus-batch counts
      to $q$ and fit unweighted. \\
    Realized-frequency Pool-IW & Sample by pool availability and weight source
      $k$ by $q_k/r_k$, for realized final-fit fraction $r_k$. \\
    Plug-in Opt-IW & Use \cref{prop:optimal-source-iw}, then the same
      realized-frequency weights. \\
    Sandwich A-optimal & Minimize estimated sandwich variance and fit
      unweighted. \\
    Placement--variance & Minimize the penalized plug-in placement--variance objective in \cref{eq:a1-biasvar-objective} and fit unweighted. \\
    \bottomrule
  \end{tabular}
\end{table}

\paragraph{A common penalty across methods.}
For final source counts $n_k$, let $r_k=n_k/N_{\rm fit}$.  The validation fold
is not refitted, so $N_{\rm fit}=3{,}670$ rather than the annotation budget
$4{,}000$.  Let $C$ be the ridge-logistic inverse penalty selected on the
designated validation fold and then held fixed across paired methods. Because
scikit-learn's \texttt{lbfgs} objective is a summed loss plus
$\|\theta\|^2/(2C)$, the curvature of the corresponding mean-loss penalty is
\begin{equation}
  \widehat\rho=\frac{1}{C N_{\rm fit}}.
  \label{eq:a1-fit-ridge}
\end{equation}
All weighted fits first normalize their observed weights to mean one, so the
same $\widehat\rho$ applies to weighted and unweighted methods.

Let $(\widehat H_k,\widehat V_k)$ be the fixed cross-fitted pilot Hessian and
centered score-covariance blocks, and estimate every source center
$\widehat\theta_k^{\widehat\rho}$ at this same mean-loss ridge. For sources with fewer than $30$ retained pilot rows,
we use the unweighted pooled pilot center at the same ridge penalty. The corresponding local linear term is
\begin{equation}
 \widehat G_k^{\widehat\rho}
 = (\widehat H_k+\widehat\rho I)
   \widehat\theta_k^{\widehat\rho}.
 \label{eq:a1-source-linear-term}
\end{equation}
These centers define the local linear terms under a common ridge convention. Define
\begin{align}
 \widehat H_q&=\sum_kq_k\widehat H_k,
 &\widehat\Omega_r&=\sum_kr_k\widehat V_k,\nonumber\\
 \widehat{\mathcal B}_r^{\widehat\rho}
   &=\sum_kr_k\widehat H_k+\widehat\rho I,
 &\widehat\theta_r^{\widehat\rho}
   &=(\widehat{\mathcal B}_r^{\widehat\rho})^{-1}
     \sum_kr_k\widehat G_k^{\widehat\rho}.
 \label{eq:a1-ridge-map}
\end{align}
Thus $\widehat{\mathcal B}_r^{\widehat\rho}$ is the sandwich bread. Put
$\widehat{\mathcal B}_q^{\widehat\rho}=\widehat H_q+\widehat\rho I$,
$\widehat\theta_q^{\widehat\rho}$ equal to
\cref{eq:a1-ridge-map} at $r=q$, and
$\widehat\delta_r=\widehat\theta_r^{\widehat\rho}-
\widehat\theta_q^{\widehat\rho}$.

The held-out endpoint is the unpenalized deployment loss. We use the pilot-based quadratic surrogate $\widehat R_q(\theta)=\tfrac12\theta^\top\widehat H_q\theta-(\sum_kq_k\widehat G_k^{\widehat\rho})^\top\theta$. Since
$\nabla\widehat R_q(\widehat\theta_q^{\widehat\rho})
=-\widehat\rho\widehat\theta_q^{\widehat\rho}$, its local placement
difference is
\begin{equation}
 \widehat{\mathcal P}_q^{\widehat\rho}(r)
 =-\widehat\rho
   (\widehat\theta_q^{\widehat\rho})^\top\widehat\delta_r
  +\frac12\|\widehat\delta_r\|_{\widehat H_q}^2.
 \label{eq:a1-ridge-placement}
\end{equation}
The linear term accounts for evaluating an unpenalized risk at a target fitted
with ridge. The corresponding sandwich term is
\begin{equation}
 \widehat{\mathcal V}_q^{\widehat\rho}(r)
 =\frac{1}{2N_{\rm fit}}\operatorname{tr}\!\left[
  \widehat H_q(\widehat{\mathcal B}_r^{\widehat\rho})^{-1}
  \widehat\Omega_r
  (\widehat{\mathcal B}_r^{\widehat\rho})^{-1}\right].
 \label{eq:a1-ridge-sandwich}
\end{equation}
Sandwich A-optimal allocation minimizes \cref{eq:a1-ridge-sandwich}; the
unweighted placement--variance allocation minimizes
\begin{equation}
 \widehat{\mathcal J}_q^{\widehat\rho}(r)
 =\widehat{\mathcal P}_q^{\widehat\rho}(r)
  +\widehat{\mathcal V}_q^{\widehat\rho}(r).
 \label{eq:a1-biasvar-objective}
\end{equation}
The value and analytic derivative use the identical map in
\cref{eq:a1-ridge-map}.  Holding the pilot blocks and $\widehat\rho$ fixed,
its coordinate derivative (and hence its derivative along simplex-tangent
directions) is
\begin{equation}
 \frac{\partial\widehat\theta_r^{\widehat\rho}}{\partial r_k}
 = (\widehat{\mathcal B}_r^{\widehat\rho})^{-1}
   \left(\widehat G_k^{\widehat\rho}
         -\widehat H_k\widehat\theta_r^{\widehat\rho}\right).
 \label{eq:a1-ridge-map-derivative}
\end{equation}
In particular,
\begin{equation}
 \frac{\partial\widehat{\mathcal P}_q^{\widehat\rho}(r)}{\partial r_k}
 =\left(\widehat H_q\widehat\delta_r
        -\widehat\rho\widehat\theta_q^{\widehat\rho}\right)^\top
  (\widehat{\mathcal B}_r^{\widehat\rho})^{-1}
  \left(\widehat G_k^{\widehat\rho}
        -\widehat H_k\widehat\theta_r^{\widehat\rho}\right).
 \label{eq:a1-ridge-placement-gradient}
\end{equation}

For ridge-coherent plug-in Opt-IW, the source coefficient is
\begin{equation}
 \widehat a_k^{\widehat\rho}
 =\operatorname{tr}\!\left[
   \widehat H_q(\widehat{\mathcal B}_q^{\widehat\rho})^{-1}
   \widehat V_k
   (\widehat{\mathcal B}_q^{\widehat\rho})^{-1}\right].
 \label{eq:a1-ridge-ak}
\end{equation}
Let $z_i$ and $y_i$ denote the cross-fitted pilot representation and binary
label, let $\widehat p_i$ be its out-of-fold fitted probability, and define
$\widehat\psi_i=z_i(\widehat p_i-y_i)$. For sources with few pilot examples,
the pooled fallback is
the ordinary centered covariance over the $n_1$ pilot rows used in the final fit,
\begin{align}
 \overline\psi_{\rm pool}
   &=n_1^{-1}\sum_{i=1}^{n_1}\widehat\psi_i,\nonumber\\
 \widehat V_{\rm pool}
   &=\frac{1}{n_1-1}\sum_{i=1}^{n_1}
     (\widehat\psi_i-\overline\psi_{\rm pool})
     (\widehat\psi_i-\overline\psi_{\rm pool})^\top,\nonumber\\
 \widehat a_{\rm pool}^{\widehat\rho}
   &=\operatorname{tr}\!\left[
     \widehat H_q(\widehat{\mathcal B}_q^{\widehat\rho})^{-1}
     \widehat V_{\rm pool}
     (\widehat{\mathcal B}_q^{\widehat\rho})^{-1}\right].
 \label{eq:a1-ridge-apool}
\end{align}
This is a row-level pilot-frequency covariance, not an equal-source average.
For $h_k<30$ pilot rows we use the specified shrinkage
$\widetilde a_k^{\widehat\rho}=\gamma_k\widehat a_k^{\widehat\rho}
+(1-\gamma_k)\widehat a_{\rm pool}^{\widehat\rho}$ with
$\gamma_k=h_k/(h_k+64)$; otherwise
$\widetilde a_k^{\widehat\rho}=\widehat a_k^{\widehat\rho}$.  Feasible final
counts minimize $\sum_kq_k^2\widetilde a_k^{\widehat\rho}/n_k$.  Every selected row from
source $k$ then receives raw weight $q_k/r_k$ before mean-one normalization.
Pool-IW applies the same weighting rule to pool-proportional counts. If
$m^{(2)}$ is the phase-two acquisition mixture and $\alpha_{\rm fit}=n_1/(n_1+n_2)$ is the pilot fraction among fitted rows, then
$r=\alpha_{\rm fit}\widehat\pi+(1-\alpha_{\rm fit})m^{(2)}$ is the final
fitted mixture used in every reported weight.

These are penalized pilot plug-in criteria.  The population propositions in
the main text remain unpenalized, and reuse of pilot outcomes to estimate the
blocks, choose counts, and fit the final model precludes a claim of exact
finite-sample unbiasedness.

\paragraph{Numerical optimization.}
The design criteria are evaluated on the rank-$64$ pilot subspace, while the
final ridge-logistic model is fitted in the full $3{,}584$-dimensional Qwen
feature space. Continuous allocations are optimized from five deterministic
starts and rounded subject to source-support, lower-count, and finite-pool cap
constraints. We then refine the rounded solution through feasible single-label
exchanges. The same map in \cref{eq:a1-ridge-map} defines both the objective and
its analytic derivative. The code repository provides per-seed source counts,
weight diagnostics, intermediate estimates, and the records underlying
\cref{tab:a1-absolute,tab:a1-weight-diagnostics,tab:a1-target-specific}.

\begin{table}[t]
\centering
\caption{Absolute target-averaged source-allocation endpoints at $\lambda=.8$ and
$T=4{,}000$ (20 paired seeds). Accuracy is in percent; loss is
deployment-weighted binary log loss.}
\label{tab:a1-absolute}
\scriptsize
\setlength{\tabcolsep}{3.2pt}
\begin{tabular}{@{}lrrrrrr@{}}
\toprule
& \multicolumn{2}{c}{SHP} & \multicolumn{2}{c}{UF} & \multicolumn{2}{c}{HH-RLHF} \\
Method & Acc. & Loss & Acc. & Loss & Acc. & Loss \\
\midrule
Deployment-proportional & 68.47 & .6104 & 70.08 & .6710 & 58.67 & 1.0178 \\
Final-count matching & 68.34 & .6103 & 70.16 & .6717 & 58.94 & 1.0179 \\
Realized-frequency Pool-IW & 64.99 & .6465 & 67.94 & .6894 & 57.61 & .9862 \\
Plug-in Opt-IW & 67.87 & .6108 & 70.13 & .6616 & 58.90 & 1.0161 \\
Sandwich A-optimal & 66.87 & .6217 & 69.69 & .6749 & 57.76 & 1.0076 \\
Placement--variance & 68.47 & .6106 & 70.07 & .6790 & 58.89 & 1.0218 \\
\bottomrule
\end{tabular}
\end{table}

\begin{table}[t]
\centering
\caption{Weight concentration under Pool-IW and Opt-IW at $\lambda=.8$.
Entries are medians over both targets and 20 seeds. Variance share is the
largest source's share of the estimated sum of per-source variance
contributions.}
\label{tab:a1-weight-diagnostics}
\scriptsize
\setlength{\tabcolsep}{4.0pt}
\begin{tabular}{@{}llrrr@{}}
\toprule
Dataset & Estimator & ESS/$N_{\rm fit}$ & Max normalized weight & Largest-source share \\
\midrule
SHP & Pool-IW & .062 & 21.32 & .993 \\
    & Opt-IW  & .659 &  1.87 & .786 \\
UF  & Pool-IW & .044 & 34.61 & .998 \\
    & Opt-IW  & .631 &  1.88 & .892 \\
HH  & Pool-IW & .278 &  4.59 & .985 \\
    & Opt-IW  & .980 &  1.08 & .815 \\
\bottomrule
\end{tabular}
\end{table}

\begin{table}[t]
\centering
\caption{Target-specific deployment-weighted accuracy (\%) underlying the
target averages in \cref{tab:a1-main}. A single-target column is not the
primary dataset-level aggregate.}
\label{tab:a1-target-specific}
\small
\setlength{\tabcolsep}{0pt}
\begin{tabular*}{\linewidth}{@{\extracolsep{\fill}}lrrrrrr@{}}
\toprule
& \multicolumn{2}{c}{SHP} & \multicolumn{2}{c}{UF} & \multicolumn{2}{c}{HH-RLHF} \\
Method & AskHR & LegalAdvice & Flan-CoT & TruthfulQA & Harmless & Helpful \\
\midrule
Deployment-proportional & 67.81 & 69.14 & 71.13 & 69.03 & 61.47 & 55.88 \\
Final-count matching & 67.55 & 69.14 & 70.99 & 69.33 & 61.94 & 55.95 \\
Realized-frequency Pool-IW & 63.35 & 66.63 & 68.49 & 67.39 & 60.60 & 54.63 \\
Plug-in Opt-IW & 66.79 & 68.96 & 71.17 & 69.08 & 61.71 & 56.08 \\
Sandwich A-optimal & 67.16 & 66.58 & 70.39 & 69.00 & 59.90 & 55.62 \\
Placement--variance & 67.85 & 69.09 & 70.99 & 69.15 & 61.62 & 56.16 \\
\bottomrule
\end{tabular*}
\end{table}

\begin{figure}[t]
  \centering
  \includegraphics[width=0.58\linewidth]{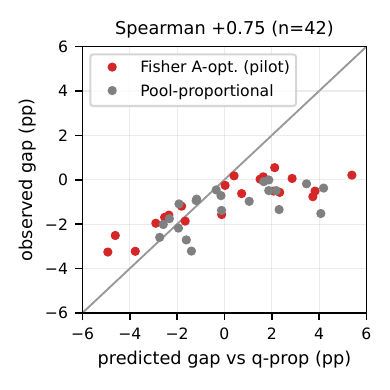}
  \caption{The target-map calculation agrees with the ordering of
  pool-proportional and pilot Fisher A-optimal source mixtures across $42$
  dataset--target--shift points (Spearman $+0.75$). Each axis is an accuracy
  gap against deployment-proportional acquisition; the diagonal marks exact
  agreement. The calculation uses no labels from the evaluated acquisitions, although mapping
  coefficients to accuracy uses the common labeled test block.}
  \label{fig:pred}
\end{figure}

\subsection{Broad Multi-Encoder Comparison}
\label{app:broad-allocation}

\begin{table}[t]
\centering
\caption{Broad deployment-shift comparison at $T=4000$. Entries are ranges of
deployment-accuracy differences from the deployment-proportional acquired-batch
baseline over two targets and three tilts (six settings). These descriptive
ranges are not confidence intervals. The comparisons
are separate from the primary family in \cref{tab:a1-main}. HS3 denotes HelpSteer3; syn. denotes shared-preference synthetic labels.}
\label{tab:alloc}
\footnotesize
\setlength{\tabcolsep}{0pt}
\begin{tabular*}{\linewidth}{@{\extracolsep{\fill}}lllll@{}}
\toprule
Setting & Fisher A-opt. & Fisher A-opt. (reference) & Margin & $q$-restricted margin \\
\midrule
SHP/qwen & $-3.3$ to $-1.1$ & $-3.2$ to $-1.2$ & $-2.9$ to $-0.4$ & $-0.2$ to $+0.4$ \\
UF/qwen & $-1.6$ to $+0.5$ & $-1.6$ to $+0.2$ & $-2.9$ to $-0.4$ & $-0.2$ to $+0.4$ \\
SHP/mistral & $-0.8$ to $+0.1$ & $-0.8$ to $-0.0$ & $-0.2$ to $+0.2$ & $-0.1$ to $+0.4$ \\
UF/mistral & $-2.0$ to $+0.2$ & $-2.0$ to $-0.2$ & $-3.2$ to $-0.9$ & $-0.5$ to $-0.0$ \\
SHP/llama & $-2.8$ to $-0.6$ & $-2.5$ to $-0.8$ & $-2.5$ to $+0.3$ & $-0.1$ to $+0.3$ \\
HH/qwen & $-2.9$ to $-0.3$ & $-3.0$ to $-0.1$ & $-9.9$ to $-0.2$ & $-2.1$ to $-0.0$ \\
HH/mistral & $-3.0$ to $-1.1$ & $-2.9$ to $-1.0$ & $-10.8$ to $-0.4$ & $-2.1$ to $-0.0$ \\
HH/llama & $-2.5$ to $-0.8$ & $-2.4$ to $-1.0$ & $-10.6$ to $-0.0$ & $-3.1$ to $+0.4$ \\
HS3/qwen & $-0.1$ to $+0.3$ & $-0.5$ to $+0.2$ & $-0.6$ to $+0.2$ & $-0.0$ to $+0.2$ \\
HS3/mistral & $-0.3$ to $+0.1$ & $-0.5$ to $+0.5$ & $-0.8$ to $+0.4$ & $-0.3$ to $+0.3$ \\
HS3/llama & $-0.5$ to $+0.3$ & $-0.4$ to $+0.2$ & $-0.1$ to $+0.2$ & $-0.4$ to $+0.1$ \\
SHP/qwen, syn. & $-0.4$ to $+0.4$ & $-0.4$ to $+0.4$ & $-1.1$ to $+0.3$ & $-0.1$ to $+0.2$ \\
UF/qwen, syn. & $-0.4$ to $+0.1$ & $-0.2$ to $-0.0$ & $-1.4$ to $-0.8$ & $-0.3$ to $+0.2$ \\
HH/qwen, syn. & $-0.5$ to $+0.1$ & $-0.3$ to $+0.0$ & $-1.5$ to $+0.2$ & $-0.0$ to $+0.1$ \\
\midrule
Setting & Pool-proportional & Placement-aware & Placement-aware (reference) & Nominal Pool-IW ($q/\pi$) \\
\midrule
SHP/qwen & $-3.2$ to $-0.4$ & $-0.8$ to $+0.2$ & $-0.5$ to $+0.3$ & $-7.0$ to $-1.0$ \\
UF/qwen & $-2.7$ to $-0.5$ & $-0.5$ to $+0.6$ & $-0.2$ to $+0.3$ & $-6.7$ to $-1.1$ \\
SHP/mistral & $-0.5$ to $-0.0$ & $-0.3$ to $+0.3$ & $-0.3$ to $+0.1$ & $-5.1$ to $-0.8$ \\
UF/mistral & $-2.6$ to $-0.9$ & $-0.5$ to $-0.1$ & $-0.6$ to $+0.0$ & $-6.8$ to $-1.4$ \\
SHP/llama & $-2.5$ to $+0.0$ & $-1.3$ to $-0.3$ & $-0.2$ to $+0.1$ & $-4.7$ to $-0.7$ \\
HH/qwen & $-9.9$ to $-0.2$ & $-0.9$ to $+0.3$ & $-0.2$ to $+0.4$ & $-2.3$ to $-0.4$ \\
HH/mistral & $-11.8$ to $-0.5$ & $-0.5$ to $+0.1$ & $-0.4$ to $+0.3$ & $-2.2$ to $-0.5$ \\
HH/llama & $-11.7$ to $-0.5$ & $-0.8$ to $+0.3$ & $-0.1$ to $+0.5$ & $-1.6$ to $+0.1$ \\
HS3/qwen & $-0.8$ to $+0.0$ & $-0.3$ to $+0.2$ & $-0.1$ to $+0.2$ & $-0.6$ to $-0.1$ \\
HS3/mistral & $-1.3$ to $+0.1$ & $-0.5$ to $+0.3$ & $-0.3$ to $+0.4$ & $-1.2$ to $+0.4$ \\
HS3/llama & $-0.4$ to $-0.2$ & $-0.3$ to $+0.1$ & $-0.5$ to $+0.0$ & $-1.2$ to $-0.1$ \\
SHP/qwen, syn. & $-0.1$ to $+0.4$ & $-0.3$ to $+0.2$ & $-0.1$ to $+0.6$ & $-4.9$ to $-0.8$ \\
UF/qwen, syn. & $-0.8$ to $-0.3$ & $-0.3$ to $+0.2$ & $-0.3$ to $+0.1$ & $-6.0$ to $-1.1$ \\
HH/qwen, syn. & $-1.5$ to $+0.1$ & $-0.2$ to $+0.0$ & $-0.2$ to $+0.2$ & $-2.0$ to $-0.4$ \\
\bottomrule
\end{tabular*}
\end{table}

The broader comparison shows three boundary conditions used in the main text.
First, constraining margin selection to deployment source quotas keeps it
within $0.6$ points of the baseline across the $24$ SHP/UF Qwen and Mistral
settings. Second, the shared-preference control substantially contracts
the gaps among unweighted designs.  Third, HH-RLHF creates the largest effects
because its harmlessness and helpfulness subsets conflict; HelpSteer3 creates
the smallest.  At matched deployment, the $2\times2$ quota/selector factorial
has mixed total margin effects from $-1.08$ to $+0.42$ points over six
dataset--encoder--budget settings and $30$ paired seeds.

%% file: sections/lora_details.tex
This evaluation asks whether the broad frozen-feature ordering persists when
the selected comparisons train a higher-capacity reward model. At
$\lambda=1$, we hold each selected label set fixed and train a
Qwen2.5-7B-Instruct model with a scalar reward head and rank-$16$ LoRA adapters
on the attention projections. The comparison includes deployment-proportional,
pool-proportional, global-margin, and Fisher A-optimal acquisition. SHP and
UltraFeedback use $15$ paired selection seeds; HH-RLHF uses five.

Each fit uses one epoch of Bradley--Terry pair loss with AdamW (learning rate
$10^{-4}$, betas $(0.9,0.999)$, epsilon $10^{-8}$, weight decay $0.01$), pair
batch size $4$, no gradient accumulation or scheduler, and $512$-token inputs
in bfloat16. The rank-$16$, alpha-$32$ adapters have zero dropout and target
\texttt{q\_proj}, \texttt{k\_proj}, \texttt{v\_proj}, and \texttt{o\_proj};
the scalar head is also trained. Each input concatenates the prompt, a newline,
and the response. The same seed indexes selection and
optimization, so the paired variation combines both sources of randomness.

\begin{table*}[t]
  \centering
  \small
  \caption{LoRA reward-model evaluation at $\lambda=1$: paired gap to
  deployment-proportional acquisition in deployment-weighted accuracy
  (percentage points), with the paired-seed count in parentheses. $^{*}$
  denotes an unadjusted two-sided paired $t$-test with $p<0.05$. This is a
  secondary evaluation, so the stars are descriptive.}
  \label{tab:lora}
 \input{lora_results_table}
\end{table*}

\Cref{tab:lora} shows that the largest source-conflict effects survive the
capacity change. On HH-RLHF, pool-proportional and global-margin acquisition
lose $8.3$ and $11.6$ points, while Fisher A-optimal acquisition is within
$0.2$ points of deployment-proportional acquisition. On SHP/legaladvice,
pool-proportional, margin, and Fisher A-optimal acquisition lose $3.6$, $5.5$,
and $4.4$ points. Effects are smaller or mixed in the remaining settings,
so the table supports the source-conflict mechanism in these settings rather
than a universal ordering. It does not evaluate the optimized IW, sandwich, or
placement--variance estimators of the primary experiment.

We also repeated $16$ fits with identical selected examples. Absolute accuracy
differences range from $0.000$ to $1.999$ points (eight are exactly zero; median
$0.039$), indicating that GPU training variability can exceed some of the
smaller contrasts in \cref{tab:lora}. These results therefore support only broad
differences, not fine-grained comparisons among nearby methods.

%% file: lora_results_table.tex
\begin{tabular}{lccc}
\toprule
Setting & Pool-prop. & Margin & Fisher A-opt. \\
\midrule
SHP/Qwen, AskHR & $-0.5$ (15) & $-2.2$ (15) & $-2.2^{*}$ (15) \\
SHP/Qwen, LegalAdvice & $-3.6^{*}$ (15) & $-5.5^{*}$ (15) & $-4.4^{*}$ (15) \\
UF/Qwen, Flan-CoT & $-0.1$ (15) & $-2.2$ (15) & $-0.1$ (15) \\
UF/Qwen, TruthfulQA & $-1.9^{*}$ (15) & $-4.0^{*}$ (15) & $+0.6$ (15) \\
HH/Qwen, Harmless & $-8.3^{*}$ (5) & $-11.6^{*}$ (5) & $+0.2$ (5) \\
\bottomrule
\end{tabular}

%% file: tie_results.tex
\subsection{Above-Transition LLM Acquisition on a Finetuned Margin Scale}
\label{app:ties-finetuned}

We repeat the UltraFeedback truthfulness study using representations from a
reward model finetuned only on decisive truthfulness labels from half of the
history prompts; acquisition-pool and test prompts are excluded from this
adaptation. The primary mean-pooled representation improves held-out decisive
accuracy from $0.763$ to $0.805$ and gives
$\hat\nu=3.295$ (prompt-bootstrap $95\%$ calibration CI $[3.224,3.368]$), placing the fitted margin scale above the transition. This interval conditions on the fitted representation and out-of-fold reward margins; each bootstrap refits only the calibration scale and tie parameter. At $T=2000$, the history-calibrated peak
band exceeds the zero-margin band by
$0.33$ percentage points (paired $t$, $p=0.0007$) and remains significant
after BH correction over six planned contrasts. At $T=10{,}000$ the same contrast is $-0.25$
points ($p=0.12$). The pilot-calibrated-peak minus zero contrasts are $-0.03$
and $+0.19$ points; the uniform-minus-zero contrasts are $-0.23$ and $-0.42$
points at the two budgets. None is significant. With last-token representations,
$\hat\nu=3.702$ but zero-margin selection is best, and both peak-centered bands
lose $0.17$--$0.32$ points. This single $+0.33$-point contrast agrees with the
fixed-$\nu$ prediction. It does not repeat at the other budget or under
last-token pooling, and it does not show a general advantage over uniform
sampling.
On the primary mean-pooled features, mean ternary log loss is
$0.9145$ for the history-calibrated peak versus $0.9182$ for zero and $0.9179$
for uniform at $T=2000$; at $T=10{,}000$ it is $0.9042$ for the
pilot-calibrated peak, $0.9049$ for zero, and $0.9067$ for uniform. Every method
beats the constant outcome-frequency predictor. We report these log losses to
describe fit and calibration.

The corresponding fixed-$\nu$ scalar information contrast is also small:
by \cref{eq:peak-curvature-ratio}, the peak carries only about $0.5\%$ more
per-comparison scalar information than zero at $\nu=3.295$, and about $2.3\%$
more at $\nu=3.702$. This curvature ratio is not an analytic ceiling on
downstream accuracy or on finite-batch risk improvement.
The source-specific estimates from the history data vary widely, ranging from
$\hat\nu=2.24$ on Flan-NIV2 to $5.45$ on UltraChat; four sources have
intervals entirely above $3$, two
entirely below it, and three straddle it.

\paragraph{Split and feature construction.}
All variants use the same fixed prompt-disjoint split and a history set capped
at $8{,}000$ prompts. With frozen representations, the model and $\nu$ are
estimated on this full set. With adapted representations, we train the
representation on one half of the history prompts and estimate $\nu$ on the
other half. Pool and test prompts
never enter adaptation. The resulting test sets contain $69{,}602$ and
$69{,}555$ rows, respectively, so comparisons across feature maps are
robustness comparisons rather than paired row-for-row contrasts.

\subsection{A Within-Corpus Source-Stratified Tie Test}
\label{app:ties-source}

Using the same adapted mean-pooled features and experimental design, we restrict the
truthfulness pool to one source on each side of the transition. On UltraChat,
the history estimate is $\hat\nu=5.33$. At $T=2000$, all
selectors lie within $0.3$ points of the zero-margin band. At $T=10{,}000$,
zero-margin selection reaches $65.77\%$ ternary accuracy and exceeds uniform,
the history-calibrated peak band, and the pilot-calibrated peak band by $0.73$, $0.76$, and
$0.80$ points (paired-$t$ $p=0.002$, $0.011$, and $0.009$); all three remain
significant after BH correction over six planned contrasts, contrary
to the fixed-$\nu$ peak heuristic. 

On Flan-NIV2, $\hat\nu=2.23$. We compare calibration using only pilot labels
with calibration using all pilot-plus-batch labels. Both variants use
arm-specific out-of-fold margins computed on the combined pilot-plus-batch
data. With pilot-label calibration, zero-margin selection exceeds an
off-center $\nu=6$ band by $0.63$ and $0.57$ points at $T=2000$ and $10{,}000$
(paired-$t$ $p=0.010$ and $0.001$), both significant after BH adjustment across
the two budgets. Using all pilot-plus-batch labels changes the fitted
calibration enough to reverse the $T=2000$ contrast to $-1.81$ points. This
reversal shows that acquisition and calibration are coupled.

Across these source-specific experiments, peak-centered selection is not a robust
recommendation. We therefore conclude that the fitted tie regime varies
materially by source. The fixed-parameter transition helps explain the regimes,
but the observed gains are small and depend on how $\nu$ is estimated, how
representations are pooled, and how predictions are calibrated. The mean-pooled
$T=2000$ experiment nevertheless contains one significant $+0.33$-point
peak-over-zero contrast, so zero-margin selection is a robust baseline here
rather than an absolute optimum.